\documentclass{midl}

\usepackage{booktabs}
\usepackage{enumitem}
\usepackage{tikz}
\usetikzlibrary{arrows.meta, calc, decorations.pathreplacing}
\definecolor{idir}{HTML}{FDAE6B}
\definecolor{ccidir}{HTML}{F16913}
\definecolor{temporalidir}{HTML}{C2500F}
\definecolor{ftidir}{HTML}{08519C}
\newcommand{\fix}{a}
\newcommand{\mov}{b}
\newcommand{\fixs}{A}
\newcommand{\movs}{B}
\newcommand{\Img}[1]{I_{#1}}
\newcommand{\Dom}{\Omega}
\newcommand{\pts}{X}
\newcommand{\pos}{\mathbf{x}}
\newcommand{\params}{\theta}
\newcommand{\paramspair}[2]{\params_{#1#2}}
\newcommand{\disp}{\mathbf{u}}
\newcommand{\warp}{\boldsymbol{\phi}}
\newcommand{\net}{f}
\newcommand{\enc}{\boldsymbol{\gamma}}
\newcommand{\penc}{\boldsymbol{\psi}}
\newcommand{\period}{T}
\newcommand{\pair}[2]{#1\to#2}
\newcommand{\out}{\mathbf{z}}
\newcommand{\outt}[3]{\out_{\params}(#1;\,t_{#2},t_{#3})}
\newcommand{\disppair}[3]{\disp_{\paramspair{#2}{#3}}(#1)}
\newcommand{\dispt}[3]{\disp_{\params}(#1;\,\pair{#2}{#3})}
\newcommand{\Lsim}{\mathcal{L}_{\mathrm{sim}}}
\newcommand{\Lcyc}{\mathcal{L}_{\mathrm{cyc}}}
\newcommand{\Lchain}{\mathcal{L}_{\mathrm{chain}}}
\newcommand{\Reg}{\mathcal{R}}
\newcommand{\wreg}{\alpha}
\newcommand{\wcyc}{\beta}
\newcommand{\NCC}{\operatorname{NCC}}

\newcommand{\defvalue}[2]{\expandafter\def\csname value@#1\endcsname{#2}}
\newcommand{\val}[1]{\ifcsname value@#1\endcsname\csname value@#1\endcsname
  \else\textbf{??#1??}\GenericWarning{}{Undefined value #1}\fi}
\defvalue{dirlab/idir/extreme}{1.16}
\defvalue{dirlab/idir/forward}{1.49}
\defvalue{dirlab/idir/reverse}{1.68}
\defvalue{dirlab/idir/sampled}{1.11}
\defvalue{dirlab/idir/folded-mean}{0.016\%}
\defvalue{dirlab/idir/folded-worst}{0.15\%}
\defvalue{dirlab/idir/time}{87\,min}
\defvalue{dirlab/idir-jacobian/extreme}{2.98}
\defvalue{dirlab/idir-jacobian/forward}{1.51}
\defvalue{dirlab/idir-jacobian/reverse}{1.69}
\defvalue{dirlab/idir-jacobian/sampled}{1.28}
\defvalue{dirlab/idir-jacobian/folded-mean}{0.036\%}
\defvalue{dirlab/idir-jacobian/folded-worst}{0.23\%}
\defvalue{dirlab/idir-jacobian/time}{9\,min}
\defvalue{dirlab/ccidir/extreme}{1.10}
\defvalue{dirlab/ccidir/forward}{1.38}
\defvalue{dirlab/ccidir/reverse}{1.52}
\defvalue{dirlab/ccidir/sampled}{1.08}
\defvalue{dirlab/ccidir/folded-mean}{0.0089\%}
\defvalue{dirlab/ccidir/folded-worst}{0.026\%}
\defvalue{dirlab/ccidir/time}{11\,min}
\defvalue{dirlab/temporal/extreme}{1.08}
\defvalue{dirlab/temporal/forward}{1.32}
\defvalue{dirlab/temporal/reverse}{1.40}
\defvalue{dirlab/temporal/sampled}{1.08}
\defvalue{dirlab/temporal/folded-mean}{0.067\%}
\defvalue{dirlab/temporal/folded-worst}{0.31\%}
\defvalue{dirlab/temporal/time}{20\,min}
\defvalue{dirlab/temporal-no-chain/extreme}{1.07}
\defvalue{dirlab/temporal-no-chain/forward}{1.44}
\defvalue{dirlab/temporal-no-chain/reverse}{1.53}
\defvalue{dirlab/temporal-no-chain/sampled}{1.09}
\defvalue{dirlab/temporal-no-chain/folded-mean}{0.065\%}
\defvalue{dirlab/temporal-no-chain/folded-worst}{0.29\%}
\defvalue{dirlab/temporal-no-chain/time}{6\,min}
\defvalue{dirlab/before/extreme}{1.19}
\defvalue{dirlab/before/forward}{1.13}
\defvalue{dirlab/before/reverse}{1.19}
\defvalue{dirlab/before/sampled}{1.09}
\defvalue{dirlab/before/folded-mean}{0.063\%}
\defvalue{dirlab/before/folded-worst}{0.20\%}
\defvalue{dirlab/before/time}{51\,s}
\defvalue{dirlab/ftidir/extreme}{1.20}
\defvalue{dirlab/ftidir/forward}{1.10}
\defvalue{dirlab/ftidir/reverse}{1.14}
\defvalue{dirlab/ftidir/sampled}{1.13}
\defvalue{dirlab/ftidir/folded-mean}{0.000027\%}
\defvalue{dirlab/ftidir/folded-worst}{0.00022\%}
\defvalue{dirlab/ftidir/time}{41\,s}
\defvalue{dirlab/speedup}{29}
\defvalue{dirlab/speedup-no-chain}{8.8}
\defvalue{dirlab/chain-cost}{3.3}
\defvalue{dirlab/unregistered/extreme}{8.46}
\defvalue{dirlab/unregistered/sampled}{4.99}

\defvalue{popi/subjects}{6}
\defvalue{popi/idir/extreme}{5.89}
\defvalue{popi/idir/forward}{1.38}
\defvalue{popi/idir/reverse}{1.30}
\defvalue{popi/idir/sampled}{1.25}
\defvalue{popi/idir/inhalation}{1.24}
\defvalue{popi/idir/folded-mean}{0.11\%}
\defvalue{popi/idir/folded-worst}{0.30\%}
\defvalue{popi/idir/time}{87\,min}
\defvalue{popi/idir-jacobian/extreme}{1.21}
\defvalue{popi/idir-jacobian/forward}{1.34}
\defvalue{popi/idir-jacobian/reverse}{1.53}
\defvalue{popi/idir-jacobian/sampled}{1.43}
\defvalue{popi/idir-jacobian/inhalation}{1.28}
\defvalue{popi/idir-jacobian/folded-mean}{0.015\%}
\defvalue{popi/idir-jacobian/folded-worst}{0.038\%}
\defvalue{popi/idir-jacobian/time}{9\,min}
\defvalue{popi/ccidir/extreme}{0.93}
\defvalue{popi/ccidir/forward}{1.26}
\defvalue{popi/ccidir/reverse}{1.18}
\defvalue{popi/ccidir/sampled}{1.25}
\defvalue{popi/ccidir/inhalation}{1.22}
\defvalue{popi/ccidir/folded-mean}{0.013\%}
\defvalue{popi/ccidir/folded-worst}{0.049\%}
\defvalue{popi/ccidir/time}{11\,min}
\defvalue{popi/temporal/extreme}{0.91}
\defvalue{popi/temporal/forward}{1.08}
\defvalue{popi/temporal/reverse}{1.09}
\defvalue{popi/temporal/sampled}{1.22}
\defvalue{popi/temporal/inhalation}{1.20}
\defvalue{popi/temporal/folded-mean}{0.058\%}
\defvalue{popi/temporal/folded-worst}{0.18\%}
\defvalue{popi/temporal/time}{20\,min}
\defvalue{popi/temporal-no-chain/extreme}{0.88}
\defvalue{popi/temporal-no-chain/forward}{1.12}
\defvalue{popi/temporal-no-chain/reverse}{1.13}
\defvalue{popi/temporal-no-chain/sampled}{1.22}
\defvalue{popi/temporal-no-chain/inhalation}{1.21}
\defvalue{popi/temporal-no-chain/folded-mean}{0.055\%}
\defvalue{popi/temporal-no-chain/folded-worst}{0.14\%}
\defvalue{popi/temporal-no-chain/time}{6\,min}
\defvalue{popi/before/extreme}{0.93}
\defvalue{popi/before/forward}{0.96}
\defvalue{popi/before/reverse}{0.95}
\defvalue{popi/before/sampled}{1.24}
\defvalue{popi/before/inhalation}{1.23}
\defvalue{popi/before/folded-mean}{0.056\%}
\defvalue{popi/before/folded-worst}{0.13\%}
\defvalue{popi/before/time}{51\,s}
\defvalue{popi/ftidir/extreme}{0.93}
\defvalue{popi/ftidir/forward}{0.92}
\defvalue{popi/ftidir/reverse}{0.92}
\defvalue{popi/ftidir/sampled}{1.22}
\defvalue{popi/ftidir/inhalation}{1.22}
\defvalue{popi/ftidir/folded-mean}{0.0024\%}
\defvalue{popi/ftidir/folded-worst}{0.0096\%}
\defvalue{popi/ftidir/time}{41\,s}
\defvalue{popi/speedup}{29}
\defvalue{popi/speedup-no-chain}{8.8}
\defvalue{popi/chain-cost}{3.3}
\defvalue{popi/unregistered/extreme}{8.12}
\defvalue{popi/unregistered/sampled}{6.14}
\defvalue{popi/unregistered/inhalation}{5.75}

\defvalue{ccta/subjects}{7}
\defvalue{ccta/pixel-mm}{0.30--0.45}
\defvalue{ccta/slice-mm}{2}
\defvalue{ccta/slices}{59--86}
\defvalue{ccta/extent-mm}{118--172}
\defvalue{ccta/tb-cv}{6--19}
\defvalue{ccta/myo-cv}{2.9}
\defvalue{ccta/myo-edes}{1.1--7.7}
\defvalue{ccta/myo-edes-median}{4.1}
\defvalue{ccta/idir/extreme}{0.86}
\defvalue{ccta/idir/forward}{0.89}
\defvalue{ccta/idir/reverse}{0.88}
\defvalue{ccta/idir/sampled}{0.92}
\defvalue{ccta/idir/folded-mean}{0.0011\%}
\defvalue{ccta/idir/folded-worst}{0.0074\%}
\defvalue{ccta/idir/time}{3.2\,h}
\defvalue{ccta/idir-jacobian/extreme}{0.81}
\defvalue{ccta/idir-jacobian/forward}{0.87}
\defvalue{ccta/idir-jacobian/reverse}{0.85}
\defvalue{ccta/idir-jacobian/sampled}{0.89}
\defvalue{ccta/idir-jacobian/folded-mean}{0.0012\%}
\defvalue{ccta/idir-jacobian/folded-worst}{0.0086\%}
\defvalue{ccta/idir-jacobian/time}{20\,min}
\defvalue{ccta/ccidir/extreme}{0.80}
\defvalue{ccta/ccidir/forward}{0.87}
\defvalue{ccta/ccidir/reverse}{0.86}
\defvalue{ccta/ccidir/sampled}{0.89}
\defvalue{ccta/ccidir/folded-mean}{0.018\%}
\defvalue{ccta/ccidir/folded-worst}{0.12\%}
\defvalue{ccta/ccidir/time}{24\,min}
\defvalue{ccta/temporal/extreme}{0.88}
\defvalue{ccta/temporal/forward}{0.88}
\defvalue{ccta/temporal/reverse}{0.88}
\defvalue{ccta/temporal/sampled}{0.92}
\defvalue{ccta/temporal/folded-mean}{0.12\%}
\defvalue{ccta/temporal/folded-worst}{0.39\%}
\defvalue{ccta/temporal/time}{34\,min}
\defvalue{ccta/temporal-no-chain/extreme}{0.88}
\defvalue{ccta/temporal-no-chain/forward}{0.89}
\defvalue{ccta/temporal-no-chain/reverse}{0.88}
\defvalue{ccta/temporal-no-chain/sampled}{0.92}
\defvalue{ccta/temporal-no-chain/folded-mean}{0.15\%}
\defvalue{ccta/temporal-no-chain/folded-worst}{0.51\%}
\defvalue{ccta/temporal-no-chain/time}{6\,min}
\defvalue{ccta/before/extreme}{0.93}
\defvalue{ccta/before/forward}{0.93}
\defvalue{ccta/before/reverse}{0.93}
\defvalue{ccta/before/sampled}{0.94}
\defvalue{ccta/before/folded-mean}{0.28\%}
\defvalue{ccta/before/folded-worst}{0.54\%}
\defvalue{ccta/before/time}{51\,s}
\defvalue{ccta/ftidir/extreme}{0.90}
\defvalue{ccta/ftidir/forward}{0.90}
\defvalue{ccta/ftidir/reverse}{0.90}
\defvalue{ccta/ftidir/sampled}{0.93}
\defvalue{ccta/ftidir/folded-mean}{0.00013\%}
\defvalue{ccta/ftidir/folded-worst}{0.00094\%}
\defvalue{ccta/ftidir/time}{41\,s}
\defvalue{ccta/speedup}{49}
\defvalue{ccta/speedup-no-chain}{8.8}
\defvalue{ccta/chain-cost}{5.6}
\defvalue{ccta/pairs}{37}
\defvalue{ccta/idir/time-network}{5\,min}
\defvalue{ccta/ccidir/time-network}{39\,s}
\defvalue{ccta/unregistered/hd95}{11.3}
\defvalue{ccta/unregistered/hd95-forward}{11.3}
\defvalue{ccta/unregistered/hd95-reverse}{11.3}
\defvalue{ccta/idir/hd95}{6.4}
\defvalue{ccta/idir/hd95-forward}{3.9}
\defvalue{ccta/idir/hd95-reverse}{4.1}
\defvalue{ccta/idir-jacobian/hd95}{10.5}
\defvalue{ccta/idir-jacobian/hd95-forward}{5.4}
\defvalue{ccta/idir-jacobian/hd95-reverse}{6.3}
\defvalue{ccta/ccidir/hd95}{10.7}
\defvalue{ccta/ccidir/hd95-forward}{5.4}
\defvalue{ccta/ccidir/hd95-reverse}{6.0}
\defvalue{ccta/temporal/hd95}{5.8}
\defvalue{ccta/temporal/hd95-forward}{5.2}
\defvalue{ccta/temporal/hd95-reverse}{5.1}
\defvalue{ccta/temporal-no-chain/hd95}{5.7}
\defvalue{ccta/temporal-no-chain/hd95-forward}{4.8}
\defvalue{ccta/temporal-no-chain/hd95-reverse}{4.8}
\defvalue{ccta/before/hd95}{2.7}
\defvalue{ccta/before/hd95-forward}{2.7}
\defvalue{ccta/before/hd95-reverse}{2.7}
\defvalue{ccta/ftidir/hd95}{3.8}
\defvalue{ccta/ftidir/hd95-forward}{3.8}
\defvalue{ccta/ftidir/hd95-reverse}{3.8}
\defvalue{ccta/idir/drift-ed}{2.1}
\defvalue{ccta/idir/drift-es}{1.9}
\defvalue{ccta/idir-jacobian/drift-ed}{3.7}
\defvalue{ccta/idir-jacobian/drift-es}{3.7}
\defvalue{ccta/ccidir/drift-ed}{2.7}
\defvalue{ccta/ccidir/drift-es}{2.9}
\defvalue{ccta/temporal/drift-ed}{0.9}
\defvalue{ccta/temporal/drift-es}{0.9}
\defvalue{ccta/temporal-no-chain/drift-ed}{1.9}
\defvalue{ccta/temporal-no-chain/drift-es}{1.7}
\defvalue{ccta/before/drift-ed}{1.1}
\defvalue{ccta/before/drift-es}{1.0}
\defvalue{ccta/ftidir/drift-ed}{0.4}
\defvalue{ccta/ftidir/drift-es}{0.3}

\defvalue{popi/ftidir/gpu-watts}{147}
\defvalue{popi/ftidir/energy}{2.0\,Wh}
\defvalue{popi/temporal/gpu-watts}{219}
\defvalue{popi/temporal/energy}{82\,Wh}
\defvalue{popi/energy-ratio}{40}
\defvalue{ccta/ftidir/gpu-watts}{147}
\defvalue{ccta/ftidir/energy}{2.0\,Wh}
\defvalue{ccta/temporal/gpu-watts}{216}
\defvalue{ccta/temporal/energy}{140\,Wh}
\defvalue{ccta/energy-ratio}{68}

\defvalue{ccta/locked-clock/speedup}{49}
\defvalue{ccta/stock-clock/speedup}{68}
\defvalue{dirlab/locked-clock/speedup}{29}
\defvalue{dirlab/stock-clock/speedup}{38}
\defvalue{popi/locked-clock/speedup}{29}
\defvalue{popi/stock-clock/speedup}{40}
\defvalue{stock-clock/ftidir/ratio}{0.67--0.68}
\defvalue{stock-clock/ftidir/mhz}{2{,}325--2{,}385}
\defvalue{stock-clock/temporal/ratio}{0.90--0.94}
\defvalue{stock-clock/temporal/mhz}{1{,}148--1{,}275}

\jmlrvolume{-- Under Review}
\jmlryear{2027}
\jmlrworkshop{Full Paper -- MIDL 2027 submission}
\editors{Under Review for MIDL 2027}

\title[Fast Temporal-IDIR]{Fast 4D Image Registration with Time-Conditioned Implicit Neural Representations}

\midlauthor{\Name{Davis Marc Vigneault\nametag{$^{1}$}} \orcid{0000-0003-3798-9812} \Email{dvigne01@stanford.edu}\\
\addr $^{1}$ Stanford University, Stanford, CA, USA \AND
\Name{Nina Maria Kerschbaumer\nametag{$^{1}$}} \orcid{0009-0004-4372-6984} \Email{nkersch@stanford.edu}\\
\Name{Charles Sillett\nametag{$^{1}$}} \orcid{0000-0003-2930-7818} \Email{csillett@stanford.edu}\\
\Name{Gabriel Mistelbauer\nametag{$^{1}$}} \orcid{0000-0003-2333-5404} \Email{gmistelb@stanford.edu}\\
\Name{Veit Sandfort\nametag{$^{1,2}$}} \orcid{0000-0001-7218-9306} \Email{veit.sandfort@gmail.com}\\
\addr $^{2}$ Veterans Affairs Palo Alto Health Care System, Palo Alto, CA, USA \AND
\Name{Dominik Fleischmann\nametag{$^{1}$}} \orcid{0000-0003-0715-0952} \Email{d.fleischmann@stanford.edu}
}

\begin{document}

\maketitle

\begin{abstract}
Registration with implicit neural representations (INRs), originally proposed
for image pairs as implicit deformable image registration (IDIR), has been
extended to image sequences; one such extension, Temporal-IDIR, conditions a
single displacement-field network on time. However,
Temporal-IDIR's network is large (five hidden layers of 512 units) and slow to
optimize, and the contributions of its individual design features to accuracy
and training time have not been systematically investigated. We build Fast
Temporal-IDIR (ftIDIR), a time-conditioned INR, up from a minimal base by
greedy forward selection with objective rules, then tune it for speed
and minimal folding within a small accuracy margin. For design and tuning, we use a
public 4D lung CT dataset (DIR-Lab; 10 subjects). We test ftIDIR on two held-out
datasets: a second public 4D lung CT dataset (POPI; \val{popi/subjects}
subjects) and an in-house 4D cardiac computed tomography angiography (CCTA)
dataset (\val{ccta/subjects}
subjects). Our network (three hidden layers of 256 units; 0.14\,M vs 1.1\,M
parameters) trains in \val{popi/ftidir/time} per subject on POPI and
\val{ccta/ftidir/time} on CCTA, versus \val{popi/temporal/time} and
\val{ccta/temporal/time} for Temporal-IDIR (\val{popi/speedup}$\times$ and
\val{ccta/speedup}$\times$ faster). On POPI, our landmark error between end
inspiration and end expiration does not differ significantly from
Temporal-IDIR's (\val{popi/ftidir/extreme} vs \val{popi/temporal/extreme}\,mm)
and is significantly lower when the landmarks are tracked through
consecutive phases (\val{popi/ftidir/forward} vs
\val{popi/temporal/forward}\,mm). On CCTA, ours achieves a
higher mean Dice than Temporal-IDIR for labels propagated from end diastole to
end systole (\val{ccta/ftidir/forward} vs \val{ccta/temporal/forward}),
significantly so when they are tracked through consecutive phases but not when
they are registered directly, and a
significantly lower 95th-percentile Hausdorff distance when registered
directly (\val{ccta/ftidir/hd95} vs \val{ccta/temporal/hd95}\,mm). Without
its chain loss, Temporal-IDIR is still \val{popi/speedup-no-chain}$\times$
slower than ours. In
the worst subject, the percentage of folded voxels is lower than
Temporal-IDIR's on both POPI (\val{popi/ftidir/folded-worst} vs
\val{popi/temporal/folded-worst}) and CCTA
(\val{ccta/ftidir/folded-worst} vs \val{ccta/temporal/folded-worst}).
Thus, ftIDIR is never significantly less accurate than Temporal-IDIR on
either held-out dataset, and is significantly more accurate on several
measures, at a fraction of its training time and with less folding.
Code is available at \url{https://github.com/sudomakeinstall/ftIDIR}.

\end{abstract}


\section{Introduction}

Implicit neural representations (INRs) model a signal as a continuous function of its
coordinates, typically parameterized by a multilayer perceptron (MLP). INRs were
popularized in 3D shape
modeling~\cite{parkDeepSDFLearningContinuous2019,meschederOccupancyNetworksLearning2019,chenLearningImplicitFields2019}.
Early INRs struggled to represent high-frequency signals due to spectral
bias~\cite{rahamanSpectralBiasNeural2019}, a limitation later addressed by positional
encoding (PE) of the
coordinates~\cite{mildenhallNeRFRepresentingScenes2020,tancikFourierFeaturesLet2020}
and by periodic activation functions, as in sinusoidal representation networks
\citep[SIRENs;][]{sitzmannImplicitNeuralRepresentations2020}.

More recently, \citet{wolterinkImplicitNeuralRepresentations2022} proposed
implicit deformable image registration (IDIR), in which a SIREN is
optimized to represent the displacement field between two images.
Cycle-consistent IDIR (ccIDIR) was subsequently
proposed~\cite{vanhartenRobustDeformableImage2024}, in which forward and reverse
networks are optimized jointly, with a penalty on the round-trip error. IDIR
has also been applied across the heartbeat in cardiac computed tomography
angiography (CCTA), one network per frame pair, with a signed distance
similarity term for the
myocardium~\cite{lowesImplicitNeuralRepresentations2025}. Velocity-field
INRs~\cite{garziaNeuralFieldsContinuous2025,qiuSTNeRPSpatialTemporal2025}
represent a whole sequence with one network, but register each phase only to a
single reference phase, so other pairs require composing integrated
deformations; their authors report about 25 and 48\,min of optimization per
sequence. Most recently, Temporal-IDIR~\cite{lowesTemporalPeriodicImage2026}
instead represents the displacement between any two phases of a sequence
directly with a single network, by
supplying the fixed and moving phase times as additional network inputs.
Temporal-IDIR also departs from ccIDIR in several other ways, including
replacing the cycle loss with a chain loss (their ``temporal consistency
loss''), adding a
signed distance similarity term, oversampling the end-inspiration and
end-expiration phases, harmonic PE, a larger network, and a step learning-rate
schedule over four times as many steps. Of these, only the chain loss is
ablated. Its quantitative evaluation covers only the first half of the
cycle, and its hyperparameters are chosen on the evaluation dataset, without
external validation. Finally, the authors report 12.5\,min of optimization per
4D CT, without comparison to the training times of prior methods. What each
design choice contributes to accuracy across the entire sequence, or costs in
training time, therefore remains unclear.

In this work, we propose Fast Temporal-IDIR (ftIDIR), a time-conditioned INR
that, like Temporal-IDIR, registers every phase pair of a sequence with one
network. Following objective criteria, we build it from a minimal base by
greedy forward selection, which adds an annealed PE, an exact identity for each
phase mapped to itself, and a cosine learning-rate schedule, and then tune it
for speed and freedom from folding. Like prior work, we design and tune on
DIR-Lab 4D lung
CT~\cite{castilloFrameworkEvaluationDeformable2009,castilloFourdimensionalDeformableImage2010};
unlike it, we then test ftIDIR, unchanged, on two held-out datasets: POPI 4D
lung CT~\cite{vandemeulebrouckeSpatiotemporalMotionEstimation2011} and in-house
CCTA. On both, ftIDIR is never significantly
less accurate than Temporal-IDIR, folds less, and trains
\val{popi/speedup}$\times$ (POPI) and \val{ccta/speedup}$\times$ (cardiac)
faster.

\section{Methods}\label{sec:methods}

\newcommand{\layerstep}{0.7}
\newcommand{\mlpinputs}[3]{%
  \foreach \i in {#2} {\foreach \h in {#3} {\draw[#1] (0, \i) -- (0.6, \h);}}}
\newcommand{\mlpoutputs}[3]{%
  \foreach \i in {#2} {\foreach \h in {#3} {\draw[#1] (\last, \i) -- (\outx, \h);}}}
\newcommand{\mlp}[9]{%
  \pgfmathsetmacro{\last}{0.6 + \layerstep*(#8-1)}
  \pgfmathsetmacro{\outx}{\last + 0.6}
  \path[#1, rounded corners=3pt] (0.4, -#9) rectangle (\last+0.2, #9);
  \node[above, font=\footnotesize] at ({(\last+0.6)/2}, #9) {#2};
  \begin{scope}[overlay, even odd rule, rounded corners=3pt]
    \clip (-1, -#9-1) rectangle (\outx+1, #9+1)
      ($(0.4, -#9)+(0.4pt, 0.4pt)$) rectangle ($(\last+0.2, #9)-(0.4pt, 0.4pt)$);
    \mlpinputs{edge}{#3}{#4}
    \mlpoutputs{edge}{#4}{#5}
  \end{scope}
  \begin{scope}[rounded corners=3pt]
    \clip ($(0.4, -#9)+(0.4pt, 0.4pt)$) rectangle ($(\last+0.2, #9)-(0.4pt, 0.4pt)$);
    \mlpinputs{inner edge}{#3}{#4}
    \ifnum#8>1
      \foreach \k in {1,...,\numexpr#8-1\relax} {
        \pgfmathsetmacro{\a}{0.6 + \layerstep*(\k-1)}
        \foreach \i in {#4} {\foreach \h in {#4} {
          \draw[inner edge] (\a, \i) -- (\a+\layerstep, \h);}}}
    \fi
    \mlpoutputs{inner edge}{#4}{#5}
  \end{scope}
  \foreach \k in {1,...,#8} {
    \pgfmathsetmacro{\a}{0.6 + \layerstep*(\k-1)}
    \foreach \i in {#4} {\node[neuron] at (\a, \i) {};}}
  \foreach \i in {#3} {\node[neuron] at (0, \i) {};}
  \foreach \i in {#5} {\node[neuron] at (\outx, \i) {};}
  \foreach \t/\b/\lab in {#6} {
    \draw[group] (-0.15, \b) -- node[left=3pt] {\lab} (-0.15, \t);}
  \foreach \t/\b/\lab in {#7} {
    \draw[group] (\outx+0.15, \t) -- node[right=3pt] {\lab} (\outx+0.15, \b);}
}
\newcommand{\nframes}{8}
\newcommand{\esfraction}{0.4}
\newcommand{\pairbend}{8}
\newcommand{\framesetup}{%
  \pgfmathtruncatemacro{\nlast}{\nframes - 1}
  \pgfmathtruncatemacro{\nes}{round(\esfraction * \nframes)}
  \pgfmathtruncatemacro{\nself}{round(\nframes / 8)}
}
\newcommand{\ring}[3]{%
  \foreach \k in {0, ..., \nlast} {
    \coordinate (#1\k) at ({90 - 360 / \nframes * \k}:1.45);}
  \radial{#1}{0}{#2}
  \radial{#1}{\nes}{#3}
}
\newcommand{\radial}[3]{%
  \pgfmathsetmacro{\radang}{90 - 360 / \nframes * #2}
  \node[font=\scriptsize, anchor=\radang + 180, inner sep=1pt]
    at ($(#1#2) + (\radang:3.6mm)$) {#3};
}
\newcommand{\frames}[1]{%
  \foreach \k in {0, ..., \nlast} {
    \pgfmathtruncatemacro{\pct}{round(100 * \k / \nframes)}
    \node[frame] at (#1\k) {\pct\%};}
}
\newcommand{\chainsteps}[5]{%
  \pgfmathtruncatemacro{\steps}{mod(#4 * (#3 - #2) + \nframes, \nframes)}
  \foreach \s in {1, ..., \steps} {
    \pgfmathtruncatemacro{\stepfrom}{mod(#2 + #4 * (\s - 1) + \nframes, \nframes)}
    \pgfmathtruncatemacro{\stepto}{mod(#2 + #4 * \s + \nframes, \nframes)}
    \draw[reg, #5, line width=0.9pt, shorten <=3.1mm, shorten >=3.1mm]
      (#1\stepfrom) -- (#1\stepto);}
}
\newcommand{\cola}{0}
\newcommand{\colb}{7.0}
\newcommand{\colc}{14.0}
\newcommand{\rownet}{4.4}
\newcommand{\swatch}[1]{\textcolor{#1}{\rule{1.4ex}{1.4ex}}\,}
\newcommand{\netleft}[2]{#1 - 0.6 - 0.5 * \layerstep * (#2 - 1)}
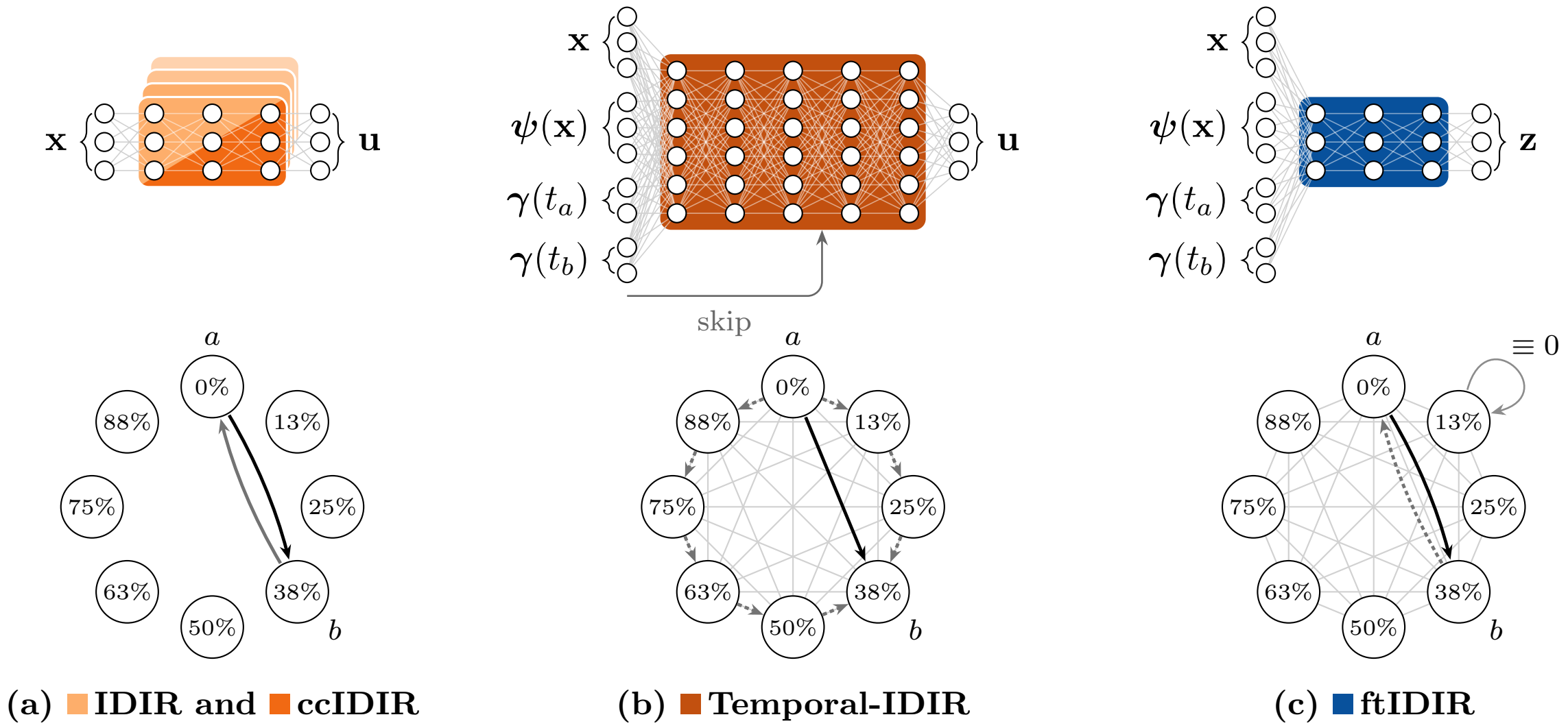
\begin{figure}[t]
\floatconts
  {fig:methods}%
  {\caption{From pairwise to temporal implicit registration: each method's
  network (top) and the phase pairs it registers (bottom). Arrows are
  registrations. Dark: the target registration; medium: those a consistency
  loss couples to it (its inverse, or a chain of consecutive steps), dashed
  if from the same network, solid if from separate ones. Light lines: the pairs one network covers.
  (a)~IDIR trains one network per pair and direction, $N(N-1)$ for all pairs
  of $N$ phases; ccIDIR trains the reverse network jointly, coupled by a
  cycle loss.
  (b)~Temporal-IDIR registers every pair with one larger network and a chain
  loss.
  (c)~ftIDIR does so at the network size of (a), with a cycle loss and exact
  identity ($\equiv0$).}}%
  {\begin{tikzpicture}[
    font=\small, x=0.8cm, y=0.8cm,
    neuron/.style={circle, draw, fill=white, inner sep=0pt,
      minimum size=1.8mm},
    edge/.style={black!18, line width=0.3pt},
    inner edge/.style={white, opacity=0.5, line width=0.3pt},
    group/.style={decorate, decoration={brace, amplitude=3pt}},
    panel/.style={font=\footnotesize\bfseries},
    layers/.style={yscale=1.375},
    skip/.style={-{Stealth[length=1.5mm]}, black!60, line width=0.5pt,
      rounded corners=4pt},
    frame/.style={circle, draw, fill=white, inner sep=0pt,
      minimum size=6mm, font=\tiny},
    reg/.style={-{Stealth[length=1.4mm, width=1.1mm]}, line width=0.5pt,
      shorten <=3.2mm, shorten >=3.2mm},
  ]
  \framesetup
  \begin{scope}[shift={({\netleft{\cola}{3}}, \rownet)}, layers]
    \foreach \k/\shade in {3/55, 2/75, 1/100} {
      \path[fill=idir!\shade, draw=white, line width=0.6pt, rounded corners=3pt]
        (0.4+0.05*\k, -0.395+0.12*\k) rectangle (0.8+2*\layerstep+0.05*\k, 0.395+0.12*\k);}
    \begin{scope}
      \clip[rounded corners=3pt] (0.4, -0.395) rectangle (0.8+2*\layerstep, 0.395);
      \fill[idir] (0.4, -0.395) rectangle (0.8+2*\layerstep, 0.395);
      \fill[ccidir] (0.4, -0.395) -- (0.8+2*\layerstep, 0.395)
        -- (0.8+2*\layerstep, -0.395) -- cycle;
    \end{scope}
    \mlp{draw=white, line width=0.6pt}{}
      {0.25, 0, -0.25}{0.25, 0, -0.25}{0.25, 0, -0.25}
      {0.25/-0.25/$\pos$}{0.25/-0.25/$\disp$}{3}{0.395}
  \end{scope}
  \begin{scope}[shift={({\netleft{\colb}{5}}, \rownet)}, layers]
    \mlp{fill=temporalidir}{}
      {1.1, 0.875, 0.65, 0.35, 0.125, -0.1, -0.4, -0.625, -0.925, -1.15}
      {0.625, 0.375, 0.125, -0.125, -0.375, -0.625}
      {0.25, 0, -0.25}
      {1.1/0.65/$\pos$, 0.35/-0.1/$\penc(\pos)$,
        -0.4/-0.625/$\enc(t_{\fix})$, -0.925/-1.15/$\enc(t_{\mov})$}
      {0.25/-0.25/$\disp$}{5}{0.77}
    \draw[skip] (0, -1.35) -- node[below, font=\scriptsize] {skip}
      (0.6+2.5*\layerstep, -1.35) -- (0.6+2.5*\layerstep, -0.77);
  \end{scope}
  \begin{scope}[shift={({\netleft{\colc}{3}}, \rownet)}, layers]
    \mlp{fill=ftidir}{}
      {1.1, 0.875, 0.65, 0.35, 0.125, -0.1, -0.4, -0.625, -0.925, -1.15}
      {0.25, 0, -0.25}
      {0.25, 0, -0.25}
      {1.1/0.65/$\pos$, 0.35/-0.1/$\penc(\pos)$,
        -0.4/-0.625/$\enc(t_{\fix})$, -0.925/-1.15/$\enc(t_{\mov})$}
      {0.25/-0.25/$\out$}{3}{0.395}
  \end{scope}
  \begin{scope}[shift={(\cola, 0)}]
    \ring{a}{$\fix$}{$\mov$}
    \draw[reg, black, line width=0.9pt] (a0) to[bend left=\pairbend] (a\nes);
    \draw[reg, black!55, line width=0.9pt] (a\nes) to[bend left=\pairbend] (a0);
    \frames{a}
    \node[panel] at (0, -2.4) {(a) \swatch{idir}IDIR and \swatch{ccidir}ccIDIR};
  \end{scope}
  \begin{scope}[shift={(\colb, 0)}]
    \ring{b}{$\fix$}{$\mov$}
    \foreach \i in {0, ..., \nlast} {\foreach \j in {0, ..., \nlast} {
      \ifnum\i<\j
        \draw[black!18, line width=0.4pt] (b\i) -- (b\j);
      \fi}}
    \chainsteps{b}{0}{\nes}{1}{black!55, dash pattern=on 1.2pt off 0.9pt}
    \chainsteps{b}{0}{\nes}{-1}{black!55, dash pattern=on 1.2pt off 0.9pt}
    \draw[reg, black, line width=0.9pt] (b0) -- (b\nes);
    \frames{b}
    \node[panel] at (0, -2.4) {(b) \swatch{temporalidir}Temporal-IDIR};
  \end{scope}
  \begin{scope}[shift={(\colc, 0)}]
    \ring{c}{$\fix$}{$\mov$}
    \foreach \i in {0, ..., \nlast} {\foreach \j in {0, ..., \nlast} {
      \ifnum\i<\j
        \draw[black!18, line width=0.4pt] (c\i) -- (c\j);
      \fi}}
    \draw[reg, black, line width=0.9pt] (c0) to[bend left=\pairbend] (c\nes);
    \draw[reg, black!55, line width=0.9pt, dash pattern=on 1.2pt off 0.9pt]
      (c\nes) to[bend left=\pairbend] (c0);
    \pgfmathsetmacro{\ang}{90 - 360 / \nframes * \nself}
    \draw[reg, black!45] (c\nself) .. controls +(\ang + 30:1.3) and +(\ang - 30:1.3) .. (c\nself);
    \frames{c}
    \node[font=\scriptsize, anchor=\ang + 180, inner sep=1pt]
      at ($(c\nself) + (\ang:8.6mm)$) {$\equiv 0$};
    \node[panel] at (0, -2.4) {(c) \swatch{ftidir}ftIDIR};
  \end{scope}
  \end{tikzpicture}}
\end{figure}

A 4D acquisition is a sequence of $N$ volumetric images, or \emph{phases}, $\Img{0},\dots,\Img{N-1}$ at
times $t_0,\dots,t_{N-1}$ over one period $\period$, on a shared spatial
domain $\Dom\subset\mathbb{R}^3$ (notation in
Appendix~\ref{app:notation}). A registration $\fix\to\mov$ maps a point $\pos$
of the fixed phase $\Img{\fix}$ to $\warp(\pos)=\pos+\disp(\pos)$ in the moving
phase $\Img{\mov}$, where $\disp$ is the displacement.

\subsection{Baseline methods}\label{sec:registration}

\subsubsection{IDIR}\label{sec:idir}

IDIR~\cite{wolterinkImplicitNeuralRepresentations2022} represents the
displacement of one pair by a SIREN $\net$ with three hidden layers of 256
units: $\disppair{\pos}{\fix}{\mov}=\net_{\paramspair{\fix}{\mov}}(\pos)$. Its
parameters $\paramspair{\fix}{\mov}$ are optimized for that pair alone by
minimizing the loss
\begin{equation}\label{eq:idir}
  \mathcal{L}(\paramspair{\fix}{\mov}) =
  \Lsim\big(\Img{\fix}(\pts_{\fix}),\, \Img{\mov}(\pts_{\fix} + \disppair{\pts_{\fix}}{\fix}{\mov})\big)
  + \wreg\, \Reg(\disp_{\paramspair{\fix}{\mov}}),
  \qquad \Lsim = -\NCC,
\end{equation}
where $\pts_{\fix}$ is a batch of points sampled in the fixed phase
$\Img{\fix}$, at which images and displacements are evaluated pointwise; $\NCC$ is the global normalized
cross-correlation over the batch; and $\Reg$ is a regularizer with
weight $\wreg$. We run IDIR with its published regularizer, a bending
penalty on the displacement's second derivatives, and, as IDIR$^\dagger$,
with ccIDIR's balanced Jacobian loss, which penalizes growth and shrinkage
equally: the single-INR control of~\cite{vanhartenRobustDeformableImage2024}
(Appendix~\ref{app:implementation}).

\subsubsection{ccIDIR}\label{sec:ccidir}

ccIDIR~\cite{vanhartenRobustDeformableImage2024} trains a second INR for
$\mov\to\fix$ jointly with the first, minimizing
$\mathcal{L}(\paramspair{\fix}{\mov}) + \mathcal{L}(\paramspair{\mov}{\fix})
+ \wcyc\Lcyc$, where the cycle loss couples the two:
\begin{equation}\label{eq:cyc}
  \begin{split}
  \Lcyc &=
  \frac{1}{3|\pts_{\fix}|}\sum_{\pos\in\pts_{\fix}}
  \big\|\disppair{\pos}{\fix}{\mov}
  + \disppair{\pos + \disppair{\pos}{\fix}{\mov}}{\mov}{\fix}\big\|^2\\
  &\mathrel{+} \frac{1}{3|\pts_{\mov}|}\sum_{\pos\in\pts_{\mov}}
  \big\|\disppair{\pos}{\mov}{\fix}
  + \disppair{\pos + \disppair{\pos}{\mov}{\fix}}{\fix}{\mov}\big\|^2.
  \end{split}
\end{equation}
At inference, ccIDIR averages each transform with the inverse of the other
(\emph{Taylor inference}), mapping $\pos$ to
$\tfrac12\big[\warp_{\paramspair{\fix}{\mov}}(\pos)
+ \widetilde{\warp}{}^{-1}_{\paramspair{\mov}{\fix}}(\pos)\big]$ for
$\fix\to\mov$, where $\widetilde{\warp}{}^{-1}_{\paramspair{\mov}{\fix}}$ is a
second-order Taylor approximation of the inverse of
$\warp_{\paramspair{\mov}{\fix}}$ about $\warp_{\paramspair{\fix}{\mov}}(\pos)$.

\subsubsection{Temporal-IDIR}\label{sec:tidir}

Temporal-IDIR~\cite{lowesTemporalPeriodicImage2026} replaces the per-pair INRs
with one network $\net_{\params}(\pos;\,t_{\fix},t_{\mov})$ that takes the
position and both phase times as inputs. Each time is encoded on the unit circle,
making the network periodic in both times with period $\period$:
\begin{equation}\label{eq:enc}
  \enc(t) = \big[\sin(2\pi t/\period),\ \cos(2\pi t/\period)\big].
\end{equation}
The network remains a SIREN that outputs the displacement, but has five
hidden layers of 512 units, a skip connection, and output weights
initialized uniformly in $\pm10^{-3}$. The position $\pos$
is concatenated with a harmonic positional encoding of each coordinate,
$\penc(\pos) = [\sin(2^k\pos'),\ \cos(2^k\pos')]_{k=0}^{K-1}$ with
$\pos' = (\pos+3)/2$.

Training samples phases as well as positions: each point in a batch $\pts$ has
its own fixed and moving phases, collected in $\fixs$ and $\movs$ with
entries $\fix$ and $\mov$, and the NCC is pooled over the batch. End inspiration (EI) and end expiration (EE) are drawn six times as often as the
other phases. The loss keeps $\Lsim$ and the balanced Jacobian regularizer, and adds a
term on a warped signed distance channel computed from the lung masks. In place of the cycle
loss, a chain loss compares three estimates of where a point $\pos$ of
$\Img{\fix}$ lies in $\Img{\mov}$ (\figureref{fig:methods}b): the direct
registration $\mathbf{y}=\pos+\dispt{\pos}{\fix}{\mov}$, and the ends
$\mathbf{y}^{+}$ and $\mathbf{y}^{-}$ of the chains of consecutive-phase
registrations from $\fix$ to $\mov$ forward and backward around the cycle.
$\Lchain$ is the mean of $\|\mathbf{y}-\mathbf{y}^{+}\| +
\|\mathbf{y}-\mathbf{y}^{-}\| + \|\mathbf{y}^{+}-\mathbf{y}^{-}\|$ over
the batch, divided by 3.

The learning rate, constant in the pairwise methods, is halved every 750
steps.\footnote{This differs from the Temporal-IDIR paper, which states every
1{,}000 steps; we follow the released code.}
Taylor inference is as in ccIDIR, but takes both transforms from the one network
and uses a first-order approximation. Temporal-IDIR$^\dagger$ drops the chain
loss, as in the Temporal-IDIR paper's ablation, and is otherwise
unchanged.

\subsection{Datasets}\label{sec:datasets}

We develop and tune ftIDIR on a public dataset of thoracic 4D CTs (ten
subjects, ten phases each) with accompanying landmarks
(DIR-Lab;~\citealp{castilloFrameworkEvaluationDeformable2009,castilloFourdimensionalDeformableImage2010}).
After fixing the network architecture and training scheme, we test on a
second public dataset of thoracic 4D CTs (six subjects, ten phases each), also
with landmarks
(POPI;~\citealp{vandemeulebrouckeSpatiotemporalMotionEstimation2011}), and on
an in-house 4D CCTA dataset (seven subjects, 20 phases each) with
segmentations predicted by a previously published
model~\cite{vigneaultCardiacComputedTomography2025,vigneaultCardiacPlanePrediction2026}. Every method trains on the whole CCTA image; only
Temporal-IDIR's signed distance term sees these labels, the same ones used
for scoring, which could provide an advantage to this baseline. Details are provided in Appendix~\ref{app:datasets}.

\subsection{Evaluation}\label{sec:evaluation}

\paragraph{Lung CT.} Landmark error is the mean distance between propagated
and annotated landmarks. Phases other than EI and EE are named by their
percentage of the respiratory cycle. We report five measures:
\begin{enumerate}[nosep, leftmargin=*, label=(\roman*)]
  \item \emph{Direct}: $\mathrm{EI}\to\mathrm{EE}$, the standard DIR-Lab measure.
  \item \emph{Tracked forward}: $\mathrm{EI}\to10\%\to\cdots\to\mathrm{EE}$,
    carrying (i)'s landmarks phase by phase.
  \item \emph{Tracked reverse}: $\mathrm{EI}\to90\%\to\cdots\to\mathrm{EE}$,
    analogous to (ii).
  \item \emph{Exhalation}: EI to each phase between EI and EE (all DIR-Lab; POPI cases 1--3).
  \item \emph{Inhalation}: EI to each phase after EE (POPI cases 1--3 only).
\end{enumerate}
Folding is the percentage of lung voxels with $\det J\le0$, the Jacobian
determinant from central differences on the voxel grid, averaged over the
registrations between EI and every other phase, in both directions.

\paragraph{CCTA.} The end-diastolic (ED) labels are carried to the
end-systolic (ES) phase, directly and tracked, and directly to every other phase.
They are scored by Dice and the 95th-percentile Hausdorff distance (HD95),
averaged over six structures: the four chambers, the myocardium, and the
aortic root (Appendix~\ref{app:ccta_structures}). Folding is the
percentage of voxels with $\det J\le0$ in the heart mask dilated by
10\,mm, averaged as on the lungs but from ED. Appendix~\ref{app:smoothness} adds consecutive phases and the SD of
$\log\det J$.

Each method is trained once (seed 42) with the same settings on every
dataset: ftIDIR's as chosen on DIR-Lab, and the baselines' as published
(Appendix~\ref{app:implementation}). Every measure uses each method's own inference, Taylor inference for ccIDIR
and both Temporal-IDIRs included. Training time is per subject. A time-conditioned network registers all
$N(N-1)/2$ phase pairs, in both directions, in one training; a pairwise
method needs a network (pair) for each. An analysis rarely needs every pair,
so we charge the pairwise methods only the $2N-3$ pairs our measures use (17 on
the lung data, 37 on CCTA): from EI (or ED) to every other phase, and the
remaining consecutive pairs around the cycle. Each pair is trained in both
directions, and a method's time is its median time per pair times $2N-3$
(Appendix~\ref{app:timing}). Baselines are compared with ftIDIR by paired
$t$-tests over subjects, with Holm correction over the baselines within each
measure ($p<0.05$).

\subsection{Greedy forward selection}\label{sec:selection}

We build ftIDIR from a minimal base network by greedy forward
selection~\cite{guyonIntroductionVariableFeature2003} on DIR-Lab. The base
is a SIREN of IDIR's shape that takes $\pos$ and both time encodings
(\equationref{eq:enc}) and outputs the displacement directly, trained by the
similarity loss alone for 10{,}000 steps at a constant learning rate of $10^{-4}$. We investigate 14
candidate features: eight taken from Temporal-IDIR (harmonic
positional encoding, skip connection, $5\times512$ network, output-weight
initialization, step learning-rate schedule, 6:1 phase weights, chain loss,
and signed distance loss), two from ccIDIR (cycle and balanced Jacobian losses), and
four of our own, defined for the base network
$\net_{\params}(\pos;\,t_{\fix},t_{\mov})$:

\begin{enumerate}[nosep, leftmargin=*, label=(\roman*)]
  \item \emph{Exact identity} ensures $\dispt{\pos}{\fix}{\fix}\equiv0$ by
  taking the displacement as a difference of network outputs
  $\outt{\pos}{\fix}{\mov}$:
  \begin{equation}\label{eq:disp}
    \dispt{\pos}{\fix}{\mov} = \outt{\pos}{\fix}{\mov} - \outt{\pos}{\fix}{\fix}.
  \end{equation}
  \item An \emph{annealed positional encoding}, as in
  Nerfies~\cite{parkNerfiesDeformableNeural2021} and
  BARF~\cite{linBARFBundleAdjustingNeural2021}, allows the network to fit a smooth
  displacement first: as the annealing progress $s$ rises linearly from 0 to 1
  over the first half of training, each frequency $k$ of $\penc$ is faded in
  over $s\in[k/K,\,(k+1)/K]$, its weight rising from 0 to 1 along a half
  cosine.
  \item A \emph{cosine schedule}~\cite{loshchilovSGDRStochasticGradient2017}
  decays the learning rate to zero along a half cosine.
  \item A \emph{centered Jacobian loss} applies ccIDIR's balanced Jacobian
  loss, $\det J + 1/\det J - 2$ with $\det J$ clipped to $[0.1, 10]$,
  to $\det J/r$, where $r=V_{\mov}/V_{\fix}$ is
  the volume ratio between the two phases of the lung containing $\pos$, from
  the lung masks; the loss is then lowest at that lung's volume change rather
  than at $\det J=1$.
\end{enumerate}

On the one network, ccIDIR's cycle loss (\equationref{eq:cyc})
needs only one direction per point, as the network gives both directions
and $(\fix,\mov)$ is drawn in either order:
\begin{equation}\label{eq:cyc_t}
  \Lcyc = \frac{1}{3|\pts|}\sum_{\pos\in\pts}
  \big\|\dispt{\pos}{\fix}{\mov}
  + \dispt{\pos + \dispt{\pos}{\fix}{\mov}}{\mov}{\fix}\big\|^2.
\end{equation}

At each step, every remaining feature is added to the current model (the
base plus the features selected so far) and trained with one seed. Its score
is the change in landmark error from the current model, which is trained with
three seeds and averaged over them, taken over the four DIR-Lab measures
(i--iv of \sectionref{sec:evaluation}). A
feature is eligible if it does not worsen the direct measure. The step
selects the eligible feature with the lowest score if its 95\% interval
over cases excludes zero; variants of one feature, such as two
learning-rate schedules, remain candidates until one is selected.
Temporal-IDIR's 6:1 phase weights are tested alongside the other features
but are not eligible, since they use knowledge of which phases are
evaluated. Selection halts once the best score improves by under 0.05\,mm.

\subsection{Tuning}\label{sec:tuning}

Greedy selection optimizes accuracy alone; we then tune the selected network
for speed and freedom from folding by fixed criteria. A setting is \emph{feasible} if it is fold-free
(folded voxels below 0.001\% on average and 0.01\% in every case) and
within a small accuracy margin (mean score and direct measure each at most
0.05\,mm worse than
the selection). The fastest feasible setting is chosen, unless one at
most $1.5\times$ slower improves the score by 0.05\,mm with a 95\% interval over
cases that excludes zero. Stages tune the cycle loss's weight and schedule
(constant, or ramped up linearly over training), the learning rate and steps,
and the network's size and $\omega$, each from the previous pick. Taylor
inference, first- or second-order, is then kept only if it improves the final
pick's score by the selection's rule. Further details, including how ties are
defined and broken, are given in Appendix~\ref{app:hparams}.

\subsection{Fast Temporal-IDIR (Ours)}\label{sec:ftidir}

ftIDIR, the result of greedy selection and tuning on DIR-Lab
(\sectionref{sec:outcome}), is a SIREN of IDIR's size that takes $\pos$, its
annealed positional encoding, and both time encodings, and outputs the
displacement with an exact identity (\equationref{eq:disp}). It is trained
with a cosine schedule on phase pairs drawn uniformly from all $N^2$ to
minimize
\begin{equation}\label{eq:ftidir}
  \mathcal{L}(\params) =
  \Lsim\big(\Img{\fixs}(\pts),\,
  \Img{\movs}(\pts + \dispt{\pts}{\fixs}{\movs})\big)
  + \tau\wcyc\Lcyc,
\end{equation}
where $\tau$, the fraction of training done, ramps the cycle loss
(\equationref{eq:cyc_t}). Like Temporal-IDIR, it registers every pair with one
network and pools the NCC over phase pairs; unlike it, it has no skip
connection, output initialization, phase weights, signed distance, chain, or
Jacobian loss, or Taylor inference.

\begin{figure}[htbp]
\floatconts
  {fig:dirlab_results}%
  {\caption{Landmark error, training time, and folding on DIR-Lab, used
  for development: the baselines and ftIDIR; hatched ($\dagger$): IDIR with
  the balanced Jacobian loss and Temporal-IDIR without its chain loss. The
  selection's steps are shown in \figureref{fig:dirlab_stages}. Left: the measures of
  Section~\ref{sec:evaluation}, mean over subjects with one standard
  deviation (values in Appendix~\ref{app:landmarks}), clipped at 3\,mm ($\uparrow$: mean + SD); IDIR$^\dagger$ fails on cases 6 and 7 (Direct: 13.2
  and 7.4\,mm; Appendix~\ref{app:implementation}). $*$: baseline differs from ftIDIR. Middle: training time
  per subject, on a log axis; the pairwise methods' is $2N-3$ pairs times the median time per
  pair. Right: folded voxels, mean over subjects (bars) and worst subject
  (ticks). Unregistered: \val{dirlab/unregistered/extreme}
  (Direct), \val{dirlab/unregistered/sampled}\,mm (Exhalation).}}%
  {\includegraphics[width=\linewidth]{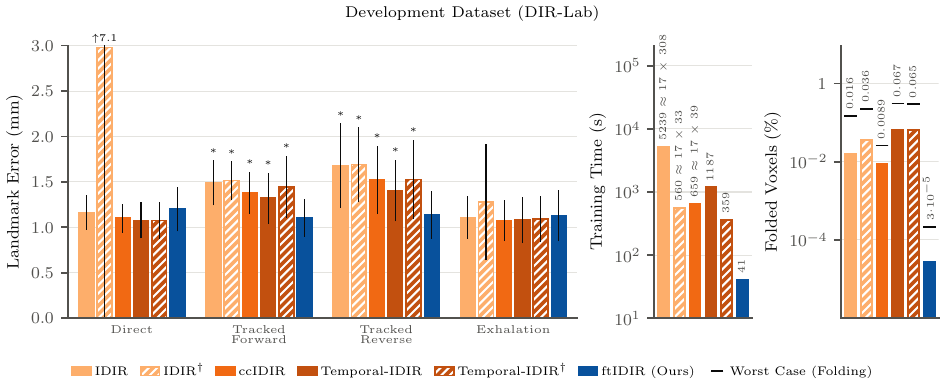}}
\end{figure}

\section{Results}\label{sec:results}

\subsection{Selection and tuning on DIR-Lab}\label{sec:outcome}

Greedy forward selection adds the annealed positional encoding, exact
identity, and cosine schedule in steps 1--3, then halts at step 4; the mean
landmark error decreases at each step from 2.46\,mm (the base) to 1.67, 1.26, and
1.17\,mm, over four measures and three seeds (\figureref{fig:dirlab_stages};
Appendix~\ref{app:greedy}).
Temporal-IDIR's 6:1 phase weights, though ineligible
(\sectionref{sec:selection}), would not have won any step. The tuning adds the cycle loss at $\wcyc=0.1$, ramped, and halves the
steps at three times the learning rate, for $0.80\times$ the selection's
training time over three seeds; Taylor inference of either order does not
improve the score and is discarded (Appendix~\ref{app:hparams}).

\begin{figure}[t]
\floatconts
  {fig:popi_results}%
  {\caption{Landmark error, training time, and folding on POPI, held out,
  as in \figureref{fig:dirlab_results} but up to 2\,mm; Exhalation and Inhalation on cases
  1--3 only. IDIR fails on case 4 (Direct: 30.4\,mm;
  Appendix~\ref{app:implementation}). Unregistered: \val{popi/unregistered/extreme}
  (Direct), \val{popi/unregistered/sampled} (Exhalation),
  \val{popi/unregistered/inhalation}\,mm (Inhalation).}}%
  {\includegraphics[width=\linewidth]{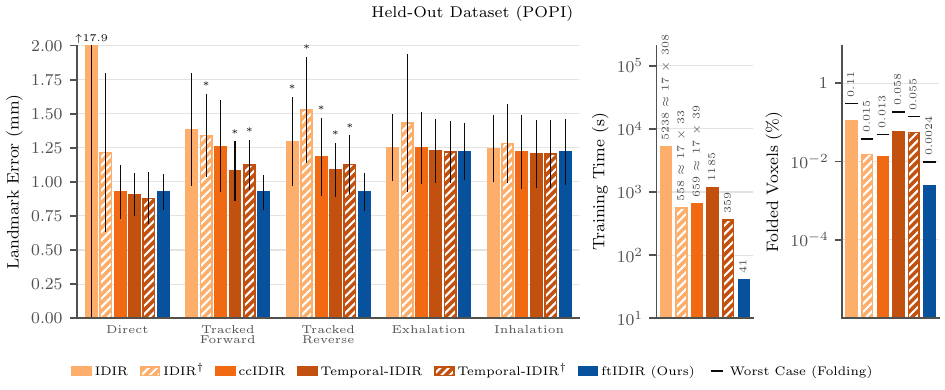}}
\end{figure}

\subsection{Lung CT}\label{sec:lung}

On POPI, ftIDIR's direct landmark error and
its error on the other phases do not differ significantly from any
baseline's (direct: \val{popi/ftidir/extreme} vs \val{popi/temporal/extreme}\,mm
for Temporal-IDIR; \figureref{fig:popi_results}). Tracked through
consecutive phases, it is significantly more accurate than every baseline
in reverse (\val{popi/ftidir/reverse} vs \val{popi/temporal/reverse}\,mm
for Temporal-IDIR), and than both Temporal-IDIRs and IDIR$^\dagger$ forward
(\val{popi/ftidir/forward} vs \val{popi/temporal/forward}\,mm), as on
DIR-Lab (\figureref{fig:dirlab_results}). It trains in \val{popi/ftidir/time} per subject,
against \val{popi/temporal/time} for Temporal-IDIR
(\val{popi/speedup}$\times$ faster) and \val{popi/temporal-no-chain/time}
without its chain loss (\val{popi/speedup-no-chain}$\times$), which
changes Temporal-IDIR's accuracy little. It folds the fewest voxels:
\val{popi/ftidir/folded-worst} in the worst subject, against
\val{popi/temporal/folded-worst} for Temporal-IDIR. See \figureref{fig:tracking} for
representative registrations.

\begin{figure}[t]
\floatconts
  {fig:ccta_results}%
  {\caption{Dice, HD95, training time, and folding on CCTA, as in
  \figureref{fig:dirlab_results}; HD95: mean over structures; dashed: value
  before registration. Tracked: ED to ES phase by phase, forward or in
  reverse. Other Phases: the ED labels registered to every other phase.}}%
  {\includegraphics[width=\linewidth]{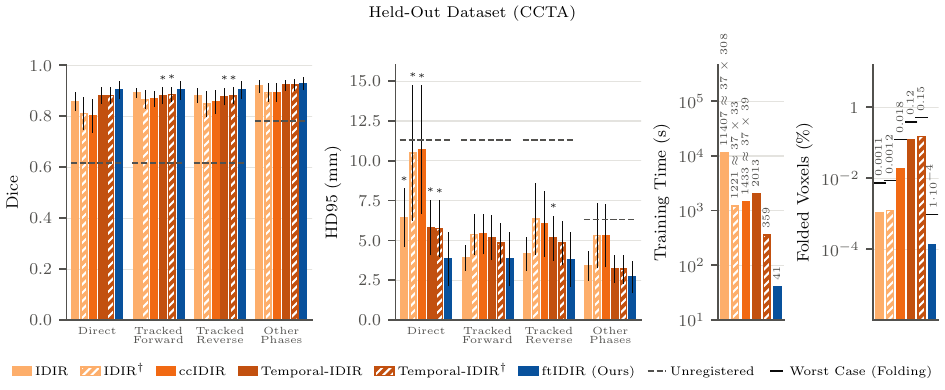}}
\end{figure}

\subsection{CCTA}\label{sec:ccta}

On CCTA (\figureref{fig:ccta_results}), ftIDIR's Dice from ED to ES is
significantly higher than both Temporal-IDIRs' when tracked
(\val{ccta/ftidir/forward} vs \val{ccta/temporal/forward} for
Temporal-IDIR) but not directly (\val{ccta/ftidir/extreme} vs
\val{ccta/temporal/extreme}), and does not differ from the pairwise
methods'. Its HD95 registered directly is significantly lower than every
baseline's (\val{ccta/ftidir/hd95} vs \val{ccta/temporal/hd95}\,mm for
Temporal-IDIR and \val{ccta/idir/hd95}\,mm for IDIR); tracked, it is lower
than Temporal-IDIR's in reverse (\val{ccta/ftidir/hd95-reverse} vs
\val{ccta/temporal/hd95-reverse}\,mm) and otherwise does not differ from any
baseline's (\val{ccta/idir/hd95-forward}\,mm forward for IDIR). Tuning trades some accuracy here (Dice
\val{ccta/before/extreme} to \val{ccta/ftidir/extreme}; HD95
\val{ccta/before/hd95} to \val{ccta/ftidir/hd95}\,mm) for far less folding
(\val{ccta/before/folded-worst} to \val{ccta/ftidir/folded-worst}, worst subject)
and shorter training (\val{ccta/before/time} to \val{ccta/ftidir/time};
Appendix~\ref{app:tuning_held_out}).
Over 20 phases, the speedup grows to
\val{ccta/speedup}$\times$ (\val{ccta/speedup-no-chain}$\times$ over
Temporal-IDIR$^\dagger$), and ftIDIR folds
\val{ccta/ftidir/folded-worst} of voxels in the worst subject, against
\val{ccta/temporal/folded-worst} for Temporal-IDIR. Tracked once around the cycle from ED, its points end a
median \val{ccta/ftidir/drift-ed}\,mm from their direct registration,
against \val{ccta/temporal/drift-ed}\,mm for Temporal-IDIR and
\val{ccta/temporal-no-chain/drift-ed}\,mm without its chain loss, and
\val{ccta/idir/drift-ed}--\val{ccta/idir-jacobian/drift-ed}\,mm for the
pairwise methods (Appendix~\ref{app:drift}).

\begin{figure}[htbp]
\floatconts
  {fig:tracking}%
  {\caption{The moving image, EI (POPI case 3, coronal slice through its
  fastest-moving landmark) or ED (one CCTA subject, four-chamber plane
  through the ED mitral annulus), and the fixed image, EE or ES, then the
  moving image warped by each method phase by phase to the fixed one
  (Tracked Forward), under its grid of 21 cells across. Where tracking
  succeeds, the warped image matches the fixed one and the grid stays on
  the anatomy. On DIR-Lab and POPI, no method was trained outside the
  lungs.}}%
  {\includegraphics[width=\linewidth]{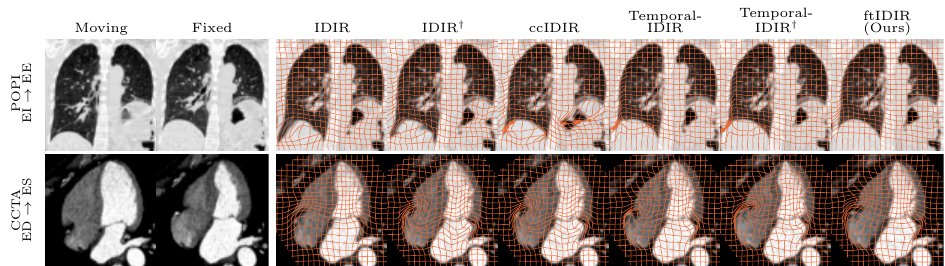}}
\end{figure}

\section{Discussion}\label{sec:discussion}

We built ftIDIR, a time-conditioned INR for 4D registration, by objective
feature selection and tuning on one public lung dataset, and tested it
unchanged on a second public lung dataset and on a private CCTA dataset with
twice as many phases. On both, it is never significantly less
accurate than Temporal-IDIR, folds less, and trains
\val{popi/speedup}--\val{ccta/speedup}$\times$ faster.

Speed matters clinically because an INR, unlike a trained registration
network, is optimized anew for every study. ftIDIR registers every phase pair
of a study in under a minute (\val{popi/ftidir/time} on POPI,
\val{ccta/ftidir/time} on CCTA), so its results can be ready when the study is
interpreted. Its shorter runtime also lowers compute costs, and it draws less
power (\val{popi/ftidir/gpu-watts} vs \val{popi/temporal/gpu-watts}\,W on the
GPU for Temporal-IDIR); the two compound, so it uses
\val{popi/energy-ratio}--\val{ccta/energy-ratio}$\times$ less energy per
study, with a correspondingly smaller environmental footprint
(Appendix~\ref{app:timing}). As every method samples a fixed number of points
per step, ftIDIR's time was the same on every subject, and its power on both
datasets, whatever the image size or number of phases; Temporal-IDIR's grew
from \val{popi/temporal/time} on POPI to \val{ccta/temporal/time} on CCTA, as
its chain loss steps through every phase.

ftIDIR's fields are also nearly free of folding: in the worst subject,
\val{popi/ftidir/folded-worst} of voxels fold on POPI and
\val{ccta/ftidir/folded-worst} on CCTA, against
\val{popi/temporal/folded-worst} and \val{ccta/temporal/folded-worst} for
Temporal-IDIR. A folded field maps tissue onto itself and cannot be inverted,
so measures derived from its Jacobian, such as local volume change in the
lungs or myocardial strain, are unreliable where it folds. ftIDIR achieves this
without any explicit regularization of its Jacobian, through its cycle loss
(Appendix~\ref{app:hparams}): a fold maps many points to one, which no
reverse map can undo.

ftIDIR keeps Temporal-IDIR's central idea, one time-conditioned network for
every phase pair, but drops most of its other features: its large network,
skip connection, output-weight initialization, chain loss, Jacobian loss,
and signed distance term were never selected; its phase weights were ineligible and
would not have been selected; and its Taylor inference did not improve
accuracy. The speedup comes from what ftIDIR drops: the chain loss, its largest
single cost; the Jacobian and signed distance losses; and a network
$8\times$ smaller, trained for half the steps. The chain loss costs Temporal-IDIR
\val{popi/chain-cost}$\times$ its time on POPI's 10 phases and
\val{ccta/chain-cost}$\times$ on CCTA's 20; without it, Temporal-IDIR
trains in \val{popi/temporal-no-chain/time} on both, still
\val{popi/speedup-no-chain}$\times$ ftIDIR's time. At the stock GPU clock, the
speedups grow, to \val{popi/stock-clock/speedup}$\times$ on POPI and \val{ccta/stock-clock/speedup}$\times$ on CCTA on one subject each
(Appendix~\ref{app:timing}).

Our study has several limitations. The held-out datasets are small, and each method was trained on them with a single
seed. The CCTA data are in-house, with automatic labels. Greedy selection adds one feature at a
time, so it can miss features that help only in combination. Finally, we
compared ftIDIR only with other displacement-field INRs; classical and
learning-based registration, and velocity-field sequence
INRs~\cite{garziaNeuralFieldsContinuous2025,qiuSTNeRPSpatialTemporal2025},
which have no public code, are left to future work.

In summary, ftIDIR registers every phase pair of a 4D study in under a
minute, with nearly fold-free fields and no significant loss of accuracy, and
settings chosen on one lung dataset carried over unchanged to cardiac CT.

\clearpage
\midlacknowledgments{The workstation and GPU used in this work were purchased with a grant from the Etta K. Moskowitz Foundation (DV).}

\bibliography{references}

\clearpage
\appendix
\section{Notation}\label{app:notation}

\begin{table}[htbp]
\floatconts
  {tab:notation}%
  {\caption{Notation. Bold symbols are vectors.}}%
  {\small\begin{tabular}{ll}
  \toprule
  Symbol & Meaning\\
  \midrule
  $\Dom\subset\mathbb{R}^3$ & spatial domain shared by all phases\\
  $\pos=(x_1,x_2,x_3)\in\Dom$ & a point, in voxel coordinates scaled to $[-1,1]$\\
  $\Img{0},\dots,\Img{N-1}:\Dom\to\mathbb{R}$ & phases of the sequence\\
  $t_0,\dots,t_{N-1}$ & times of the $N$ phases\\
  $\period$ & period of the sequence\\
  $\fix,\mov$ & fixed and moving phase indices\\
  $\pts_{\fix}\subset\Dom$ & batch of points sampled in $\Img{\fix}$\\
  $\pts\subset\Dom$ & batch of points, each with its own pair $(\fix,\mov)$\\
  $\fixs,\movs$ & fixed and moving phases of each point in $\pts$\\
  $\disp$ & displacement, from $\Img{\fix}$ to $\Img{\mov}$\\
  $\warp(\pos)=\pos+\disp(\pos)$ & transform, mapping points of $\Img{\fix}$ to $\Img{\mov}$\\
  $\det J$ & Jacobian determinant of the transform\\
  $r=V_{\mov}/V_{\fix}$ & volume ratio of the lung containing $\pos$, from its masks in $\mov$ and $\fix$\\
  $\net_{\params}$ & INR with parameters $\params$, input encodings included:\\
  & pairwise $\net_{\params}(\pos)$ or time-conditioned $\net_{\params}(\pos;\,t_{\fix},t_{\mov})$\\
  $\paramspair{\fix}{\mov}$ & parameters of the pairwise INR of $(\fix,\mov)$\\
  $\disppair{\pos}{\fix}{\mov}$ & pairwise displacement\\
  $\outt{\pos}{\fix}{\mov}$ & time-conditioned network output, the displacement up to an offset\\
  $\dispt{\pos}{\fix}{\mov}$ & time-conditioned displacement, one $\params$ for all pairs\\
  $\enc(t)$ & periodic time encoding\\
  $\penc(\pos)$ & harmonic positional encoding\\
  $K$ & number of positional encoding frequencies, $2^k$ for $k=0,\dots,K-1$\\
  $s$ & annealing progress of the positional encoding, 0 to 1\\
  $\omega$ & SIREN frequency\\
  $\mathcal{L}$ & training loss\\
  $\Lsim=-\NCC$ & similarity loss, global normalized cross-correlation over the batch\\
  $\Lcyc$ & cycle loss\\
  $\Lchain$ & chain loss of Temporal-IDIR\\
  $\Reg$ & regularizer\\
  $\wreg$, $\wcyc$ & regularization and cycle weights\\
  $\tau$ & fraction of training done\\
  \bottomrule
  \end{tabular}}
\end{table}

\FloatBarrier
\section{Datasets}\label{app:datasets}

Both lung datasets have two sets of landmarks: a \emph{two-phase} set, at
EI and EE, which Direct and the tracked measures use, and a \emph{4D} set,
on further phases, which Exhalation and Inhalation use.

\paragraph{DIR-Lab.}
The phases are 0\%, \ldots, 90\% of the respiratory cycle (DIR-Lab's T00,
\ldots, T90), from EI (0\%) through EE (50\%) and back; slices are $256^2$ or $512^2$ at 0.97--1.16\,mm and
2.5\,mm apart. The two-phase set has 300 landmarks per case. The 4D set, 75
landmarks per case on 0\%, \ldots, 50\%, overlaps it in a case-dependent share (548 of 750). We
therefore evaluate EE on the two-phase set alone and the 4D set on
10\%, \ldots, 40\%.

\paragraph{POPI.}
Slices are $512^2$ at 0.78--1.17\,mm and 2\,mm apart. EE is 60\% in
case 1 and 50\% otherwise. The two-phase set has 100--113
landmarks per case; the 4D set, in cases 1--3 only, has 100 on every phase. POPI's landmarks are
physical points, so only DIR-Lab's propagated landmarks, as in IDIR, are
rounded to voxels.

\paragraph{CCTA.}
The \val{ccta/subjects} subjects are patients who underwent clinically
indicated outpatient CCTA, collected retrospectively under an IRB-approved
protocol with a waiver of informed consent. They were scanned on a
photon-counting CT (NAEOTOM Alpha, Siemens Healthineers) with retrospective
ECG gating and ECG-based tube current modulation, so that some phases are
noisier than others, and reconstructed at 20 phases ($\period=20$), 0\%,
\ldots, 95\% of the R--R interval; slices are $512^2$ at \val{ccta/pixel-mm}\,mm and
\val{ccta/slice-mm}\,mm apart, \val{ccta/slices} slices (\val{ccta/extent-mm}\,mm). Each phase is segmented automatically into nine structures
(Appendix~\ref{app:ccta_structures}) by a previously published
method~\cite{vigneaultCardiacComputedTomography2025,vigneaultCardiacPlanePrediction2026},
without manual correction. ED is phase 0 and ES the phase of
smallest left-ventricular volume in the labels. Training covers the whole image, as a
heart mask derived from the labels would favor Dice; only Temporal-IDIR's
signed distance channel uses the labels, all structures as one.

\FloatBarrier
\section{Implementation}\label{app:implementation}

\paragraph{Shared.}
All methods share the same images, clipped to $[-1024, 3071]$\,HU, and, on
the lung data, the same lung masks, predicted by lungmask
0.2.22 (R231)~\cite{hofmanningerAutomaticLungSegmentation2020}. They are
predicted on every phase, without reference to the landmarks, so the
centered Jacobian loss, which uses them, meets the eligibility rule
(\sectionref{sec:selection}), which bars only knowledge of which phases are
evaluated. Every method
samples training points anew at every step and uses a SIREN with $\omega=32$ on voxel coordinates scaled to $[-1,1]$,
Adam~\cite{kingmaAdamMethodStochastic2015}, and seeded deterministic training. Cycle losses
are in mm and the chain loss in scaled coordinates. All methods were trained
on one workstation running Ubuntu 24.04 (Linux 6.9), with a 16-core Intel
Core i7-13700K, 64\,GB of RAM, and one NVIDIA RTX 4090 (24\,GB; driver
555.58), using Python 3.12.6, PyTorch 2.14.0 (CUDA 12.6, cuDNN 9.10.2),
NumPy 2.5.3, SciPy 1.18.1, and ITK 5.4.7, with all dependencies pinned in
the code's lock file (Appendix~\ref{app:timing}).

\paragraph{ftIDIR.}
The network takes $\pos$, $\penc(\pos)$ at $K=6$, and both time encodings
with $\period=10$ phases, 20 on CCTA (143{,}619 parameters, against
133{,}379 per pairwise INR). It samples 15{,}000 points per step from the union of the
lung masks over phases, or on CCTA from the whole image, each with its own phase pair drawn independently, so that $1/N$ of points
have $\fix=\mov$; these are kept, and the exact identity makes their
displacement zero. It trains for 5{,}000 steps from a learning rate of
$3\cdot10^{-4}$, with the cycle loss at $\wcyc=0.1$, ramped. It infers with
the network directly. Before tuning, it trained for 10{,}000 steps from
$10^{-4}$ without the cycle loss.

\paragraph{Pairwise baselines.}
IDIR and ccIDIR train each evaluated pair in both directions, charged as
$2N-3$ pairs (Appendix~\ref{app:timing}), sampling 10{,}000 points per direction from the fixed phase's
lung mask, or on CCTA from the whole image, for 2{,}500 steps at a learning rate of $10^{-4}$ with the balanced
Jacobian loss at $\wreg=0.05$ and, for ccIDIR, the cycle loss at
$\wcyc=10^{-3}$, as published~\cite{vanhartenRobustDeformableImage2024}.
IDIR$^\dagger$ is ccIDIR without its cycle loss and Taylor inference, the
single-INR control of~\cite{vanhartenRobustDeformableImage2024}. IDIR
replaces its balanced Jacobian loss with the bending penalty of IDIR's
published DIR-Lab results~\cite{wolterinkImplicitNeuralRepresentations2022},
at its published weight, and is otherwise the same. A single INR fails (mean
landmark error over 2\,mm) in 2.4\% of runs with the bending penalty and
8.3\% with the balanced Jacobian loss on
DIR-Lab~\cite{vanhartenRobustDeformableImage2024}.
The bending penalty's second derivatives make IDIR's pairs about nine times
slower to train than IDIR$^\dagger$'s.

\paragraph{Temporal-IDIR.}
Temporal-IDIR samples 15{,}000 points per step from the union of the lung masks
over phases, or on CCTA from the whole image, and otherwise follows its released settings: 10{,}000 steps,
with Jacobian, chain, and signed distance weights 0.005, 0.01, and 0.05.
Temporal-IDIR$^\dagger$ sets the chain weight to 0.

\FloatBarrier
\section{Timing}\label{app:timing}
A pairwise method's training time per subject is its median time per pair,
both directions included, times $2N-3$: the $N-1$ pairs from EI (or ED) to
every other phase, and the $N-2$ consecutive pairs around the cycle not among
them. This is 17 pairs on the lung data ($N=10$) and 37 on CCTA ($N=20$),
against the 45 and 190 needed for every pair of phases, which a
time-conditioned network provides. With a fixed reference phase, these pairs
suffice for every measure of Section~\ref{sec:evaluation}.

All training times were measured on one NVIDIA RTX 4090 with the graphics
clock locked at 1{,}200\,MHz, well below its stock boost clock, and the clock
was checked before every run, so that every method trains at the same
clock and none is throttled. The memory clock is not locked, so
steps limited by memory bandwidth are slowed less than those limited by
computation.

To check that locking the clock does not favor ftIDIR, we retrained every
method at the stock clock on one subject per dataset (the pairwise methods
on three pairs). Every method trained faster, ftIDIR the most
(\val{stock-clock/ftidir/ratio}$\times$ its locked time, at a median of \val{stock-clock/ftidir/mhz}\,MHz)
and the Temporal-IDIRs the least (\val{stock-clock/temporal/ratio}$\times$, at
\val{stock-clock/temporal/mhz}\,MHz), so every speedup grew: over Temporal-IDIR, from
\val{popi/locked-clock/speedup} to \val{popi/stock-clock/speedup}$\times$ on POPI and from \val{ccta/locked-clock/speedup} to \val{ccta/stock-clock/speedup}$\times$ on CCTA.

Training times cover the training steps alone, including recording each
step's losses. They exclude loading the
images, preparing the masks, and computing Temporal-IDIR's signed
distance maps.

Energy was measured separately on one subject per dataset, by repeating its
training alone under the same conditions, each run starting with the GPU at
or below 50\,$^\circ$C. The cumulative energy counters of the GPU (NVML)
and CPU package (Intel RAPL) were read before and after training; memory, the
power supply and the rest of the system are not counted. Every subject
trains for the same time, as every method takes a fixed number of steps on a
fixed number of points, so one subject represents its dataset. ftIDIR was run
three times on each, and its energy varied by less than 1\%; Temporal-IDIR
was run once.

\clearpage
\section{Greedy forward selection}\label{app:greedy}

\begin{figure}[htbp]
\floatconts
  {fig:dirlab_stages}%
  {\caption{Landmark error, training time, and folding on DIR-Lab, as in
  \figureref{fig:dirlab_results}, for the base network, the selection after
  each greedy step (per subject, the mean of three seeds), and ftIDIR after
  tuning (seed 42).}}%
  {\includegraphics[width=\linewidth]{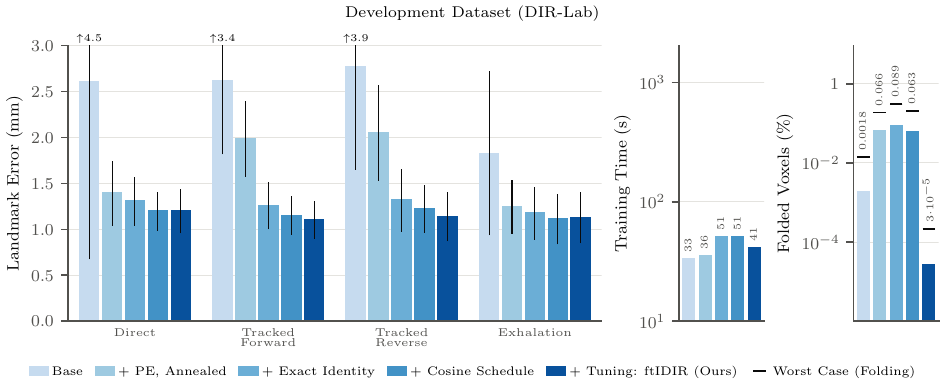}}
\end{figure}

\begin{figure}[htbp]
\floatconts
  {fig:greedy_step_1}%
  {\caption{Greedy forward selection, step 1: each feature added alone to the base,
  as its change in landmark error (bars: mean change over cases, green if
  lower and red if higher; whiskers: its 95\% interval over cases; gray band:
  two standard deviations of the starting network's mean over its three seeds), training time relative to the step's start, the base,
  and the percentage of lung voxels folded ($\det J \le 0$ by central
  differences on the voxel grid, averaged over both directions of every
  evaluated pair) as the mean over cases (bars) and the worst case (ticks),
  both on log axes. Eligible features (mean change in
  Direct over cases $\le 0$) above the dashed line; the selected feature in
  bold. Below the solid line, the base itself and Temporal-IDIR for
  comparison.}}%
  {\includegraphics[width=\linewidth]{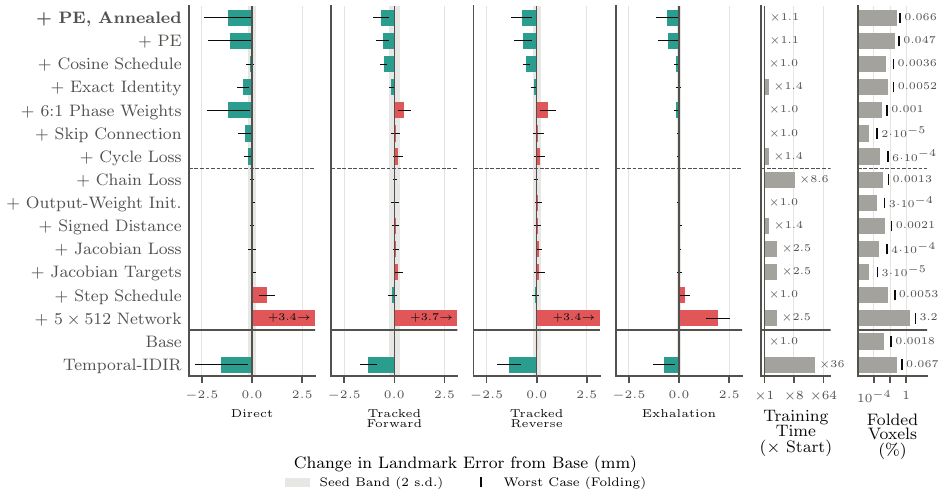}}
\end{figure}

\begin{figure}[htbp]
\floatconts
  {fig:greedy_step_2}%
  {\caption{Greedy forward selection, step 2: as Figure~\ref{fig:greedy_step_1},
  each remaining feature added to annealed positional encoding (step 1).}}%
  {\includegraphics[width=\linewidth]{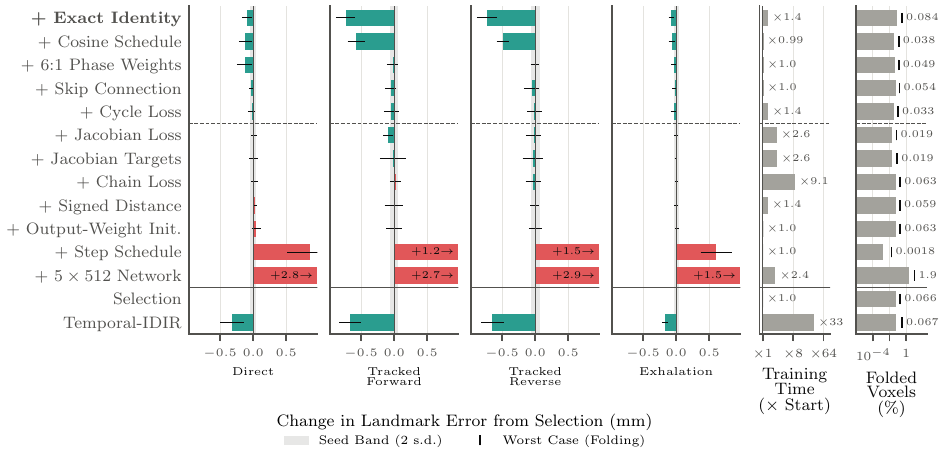}}
\end{figure}

\begin{figure}[htbp]
\floatconts
  {fig:greedy_step_3}%
  {\caption{Greedy forward selection, step 3: each remaining
  feature added to annealed positional encoding and exact identity (selected in
  steps 1 and 2), as in Figure~\ref{fig:greedy_step_2}.}}%
  {\includegraphics[width=\linewidth]{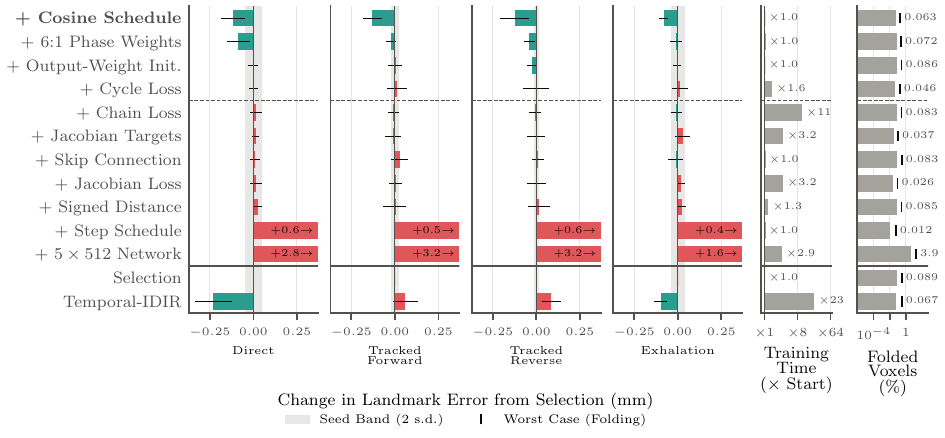}}
\end{figure}

\begin{figure}[htbp]
\floatconts
  {fig:greedy_step_4}%
  {\caption{Greedy forward selection, step 4: each remaining
  feature added to annealed positional encoding, exact identity, and the cosine
  schedule (selected in steps 1--3), as in Figure~\ref{fig:greedy_step_2}. No
  eligible feature improves the selection by 0.05\,mm, so the selection
  stops (Section~\ref{sec:selection}).}}%
  {\includegraphics[width=\linewidth]{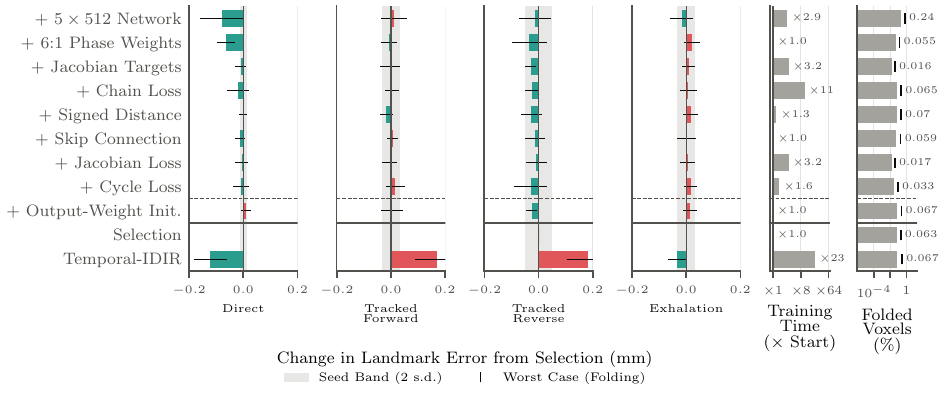}}
\end{figure}

\clearpage
\section{Hyperparameter search}\label{app:hparams}

New settings are seed 42.
Settings within 1\% of the fastest are tied: a tie keeps the previous stage's
pick, or else the setting with the fewest changes from the base, then the
learning rate closest to its, the lowest cycle weight, the least folding, and
the best score. Near the pick, the feasible cycle weights and schedules, and
learning rates of $3$--$5\cdot10^{-4}$, train in times within 0.2\% of each
other, so this rule decides among them.

\begin{figure}[htbp]
\floatconts
  {fig:tuning_cycle}%
  {\caption{Hyperparameter search, stage A: the cycle loss at weight
  $\wcyc$, constant or ramped linearly from 0 over training, added to the
  selection (below the solid line), as in
  Figure~\ref{fig:greedy_step_1}. Feasible settings, fastest first, are above the
  dashed line between rows; those carried to the next stage are in bold.
  The loss costs the same at every weight, so the four feasible settings are
  tied. $10^{-3}$ is ccIDIR's published weight.}}%
  {\includegraphics[width=\linewidth]{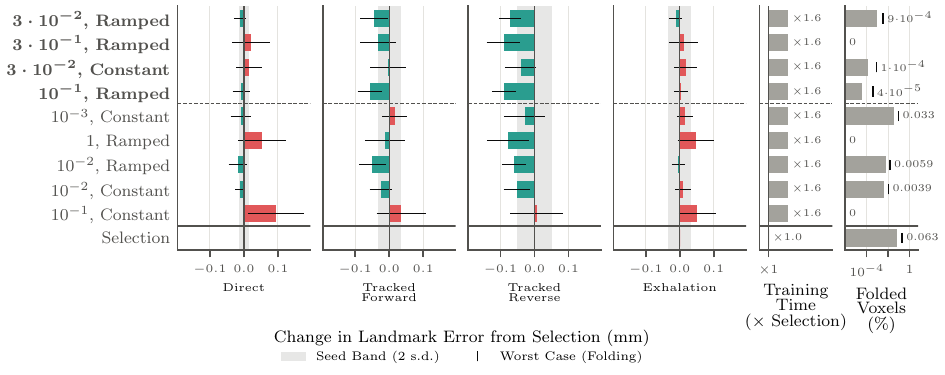}}
\end{figure}

\begin{figure}[htbp]
\floatconts
  {fig:tuning_steps}%
  {\caption{Hyperparameter search, stage B1: learning rates of $3$ and
  $5 \cdot 10^{-4}$ at 5{,}000 steps for each setting tied in stage A, as in
  Figure~\ref{fig:tuning_cycle}. Fewer steps lose 0.05 to 0.30\,mm on
  Direct. The four feasible settings are
  tied.}}%
  {\includegraphics[width=\linewidth]{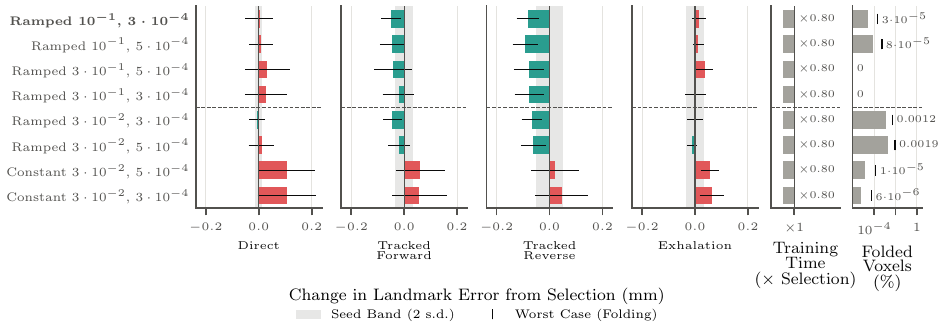}}
\end{figure}

\begin{figure}[htbp]
\floatconts
  {fig:tuning_network}%
  {\caption{Hyperparameter search, stage B2: SIREN hidden layers $\times$
  width and frequency $\omega$ at the pick of stage B1
  (Figure~\ref{fig:tuning_steps}; $3 \times 256$, $\omega = 32$), as in
  Figure~\ref{fig:tuning_cycle}. Smaller networks save up to 30\% of
  the time but are infeasible, and other values of $\omega$ save no time,
  so the pick of stage B1 is kept.}}%
  {\includegraphics[width=\linewidth]{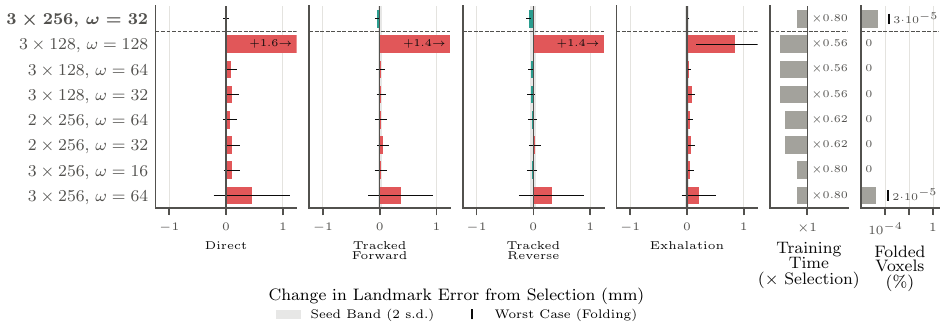}}
\end{figure}

\begin{figure}[htbp]
\floatconts
  {fig:tuning_seeds}%
  {\caption{Hyperparameter search, stage C: seeds 42--44 of the pick of
  stage B2 ($3 \cdot 10^{-4}$, Figure~\ref{fig:tuning_network}) and of the
  runner-up ($5 \cdot 10^{-4}$, Figure~\ref{fig:tuning_steps}), each and as their mean, as in
  Figure~\ref{fig:tuning_cycle}. The two are tied in time, so the pick is
  kept; $5 \cdot 10^{-4}$ is better by only $0.001 \pm 0.011$\,mm. Taylor
  inference, first- or second-order, changes the score by
  $-0.002 \pm 0.004$\,mm, and is not kept.}}%
  {\includegraphics[width=\linewidth]{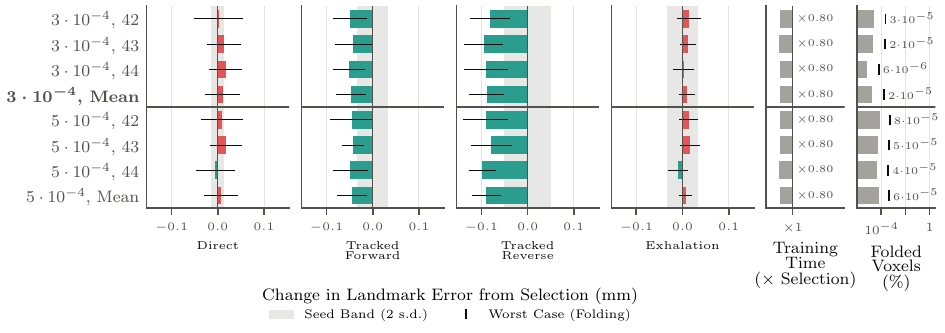}}
\end{figure}

\FloatBarrier
\clearpage
\section{Effect of tuning on the held-out data}\label{app:tuning_held_out}

\begin{table}[htbp]
\floatconts
  {tab:tuning_held_out}%
  {\caption{ftIDIR before tuning (the greedy selection) and after, on the
  held-out datasets: means over subjects, and the percentage of folded
  voxels in the worst subject.}}%
  {\small
  \begin{tabular}{lrr}
  \toprule
  & Before Tuning & ftIDIR \\
  \midrule
  \multicolumn{3}{l}{\emph{POPI}} \\
  Landmark error, direct (mm) & \val{popi/before/extreme} & \val{popi/ftidir/extreme} \\
  Landmark error, tracked forward (mm) & \val{popi/before/forward} & \val{popi/ftidir/forward} \\
  Landmark error, tracked reverse (mm) & \val{popi/before/reverse} & \val{popi/ftidir/reverse} \\
  Landmark error, exhalation (mm) & \val{popi/before/sampled} & \val{popi/ftidir/sampled} \\
  Landmark error, inhalation (mm) & \val{popi/before/inhalation} & \val{popi/ftidir/inhalation} \\
  Folded voxels, worst subject & \val{popi/before/folded-worst} & \val{popi/ftidir/folded-worst} \\
  Training time & \val{popi/before/time} & \val{popi/ftidir/time} \\
  \midrule
  \multicolumn{3}{l}{\emph{CCTA}} \\
  Dice, direct & \val{ccta/before/extreme} & \val{ccta/ftidir/extreme} \\
  Dice, tracked forward & \val{ccta/before/forward} & \val{ccta/ftidir/forward} \\
  Dice, tracked reverse & \val{ccta/before/reverse} & \val{ccta/ftidir/reverse} \\
  Dice, other phases & \val{ccta/before/sampled} & \val{ccta/ftidir/sampled} \\
  HD95, direct (mm) & \val{ccta/before/hd95} & \val{ccta/ftidir/hd95} \\
  HD95, tracked forward (mm) & \val{ccta/before/hd95-forward} & \val{ccta/ftidir/hd95-forward} \\
  HD95, tracked reverse (mm) & \val{ccta/before/hd95-reverse} & \val{ccta/ftidir/hd95-reverse} \\
  Folded voxels, worst subject & \val{ccta/before/folded-worst} & \val{ccta/ftidir/folded-worst} \\
  Training time & \val{ccta/before/time} & \val{ccta/ftidir/time} \\
  \bottomrule
  \end{tabular}}
\end{table}

\clearpage
\section{Landmark error on the lung data}\label{app:landmarks}

\begin{table}[htbp]
\floatconts
  {tab:landmarks}%
  {\caption{Landmark error (mm) on DIR-Lab, used for development, and POPI,
  held out: the measures of Section~\ref{sec:evaluation}, mean $\pm$ SD over
  subjects, as in \figureref{fig:dirlab_results,fig:popi_results}; on POPI,
  Exhalation and Inhalation on cases 1--3 only. $^*$: baseline differs from
  ftIDIR.}}%
  {\small\setlength{\tabcolsep}{3.5pt}
  \begin{tabular}{lrrrrr}
\toprule
Method & Direct & Tracked Forward & Tracked Reverse & Exhalation & Inhalation \\
\midrule
\multicolumn{6}{l}{\emph{DIR-Lab (development)}} \\
IDIR & 1.16 $\pm$ 0.19 & 1.49 $\pm$ 0.25$^*$ & 1.68 $\pm$ 0.47$^*$ & 1.11 $\pm$ 0.23 & -- \\
IDIR$^\dagger$ & 2.98 $\pm$ 4.10 & 1.51 $\pm$ 0.21$^*$ & 1.69 $\pm$ 0.41$^*$ & 1.28 $\pm$ 0.64 & -- \\
ccIDIR & 1.10 $\pm$ 0.16 & 1.38 $\pm$ 0.23$^*$ & 1.52 $\pm$ 0.38$^*$ & 1.08 $\pm$ 0.23 & -- \\
Temporal-IDIR & 1.08 $\pm$ 0.20 & 1.32 $\pm$ 0.28$^*$ & 1.40 $\pm$ 0.34$^*$ & 1.08 $\pm$ 0.25 & -- \\
Temporal-IDIR$^\dagger$ & 1.07 $\pm$ 0.20 & 1.44 $\pm$ 0.34$^*$ & 1.53 $\pm$ 0.44$^*$ & 1.09 $\pm$ 0.25 & -- \\
ftIDIR (Ours) & 1.20 $\pm$ 0.24 & 1.10 $\pm$ 0.21 & 1.14 $\pm$ 0.27 & 1.13 $\pm$ 0.28 & -- \\
\midrule
\multicolumn{6}{l}{\emph{POPI}} \\
IDIR & 5.89 $\pm$ 12.03 & 1.38 $\pm$ 0.41 & 1.30 $\pm$ 0.33$^*$ & 1.25 $\pm$ 0.25 & 1.24 $\pm$ 0.25 \\
IDIR$^\dagger$ & 1.21 $\pm$ 0.58 & 1.34 $\pm$ 0.30$^*$ & 1.53 $\pm$ 0.39$^*$ & 1.43 $\pm$ 0.51 & 1.28 $\pm$ 0.29 \\
ccIDIR & 0.93 $\pm$ 0.20 & 1.26 $\pm$ 0.34 & 1.18 $\pm$ 0.29$^*$ & 1.25 $\pm$ 0.26 & 1.22 $\pm$ 0.27 \\
Temporal-IDIR & 0.91 $\pm$ 0.16 & 1.08 $\pm$ 0.22$^*$ & 1.09 $\pm$ 0.20$^*$ & 1.22 $\pm$ 0.23 & 1.20 $\pm$ 0.25 \\
Temporal-IDIR$^\dagger$ & 0.88 $\pm$ 0.19 & 1.12 $\pm$ 0.19$^*$ & 1.13 $\pm$ 0.21$^*$ & 1.22 $\pm$ 0.23 & 1.21 $\pm$ 0.25 \\
ftIDIR (Ours) & 0.93 $\pm$ 0.13 & 0.92 $\pm$ 0.13 & 0.92 $\pm$ 0.14 & 1.22 $\pm$ 0.21 & 1.22 $\pm$ 0.24 \\
\bottomrule
\end{tabular}
}
\end{table}

\clearpage
\section{CCTA by structure}\label{app:ccta_structures}

Of the nine labeled structures, three are
merged and one is excluded. The LV is evaluated together with its outflow
tract and its papillary muscles and trabeculations, as in clinical
measurements of LV volume. The ascending aorta is excluded: unlike the other
structures, it lies only partly within the field of view, so its labels are
cut at the image edge. As a check of segmentation quality, the myocardial
volume, which should not change over the cycle, differs between ED and ES by
\val{ccta/myo-edes}\% (median \val{ccta/myo-edes-median}\%).

\begin{table}[htbp]
\floatconts
  {tab:ccta_structures}%
  {\caption{CCTA by structure: Dice and 95th-percentile Hausdorff
  distance (HD95) of the ED labels registered directly to ES (Direct in
  \figureref{fig:ccta_results}), as the mean over the seven subjects, and
  of the ED labels on ES before registration (Unregistered). Myo:
  myocardium; LV, RV: left and right ventricle, the LV with its outflow
  tract, papillary muscles and trabeculations; LA, RA: left and right
  atrium; Root: aortic root; Mean: over structures.
  The best method of each column in bold.}}%
  {\small\setlength{\tabcolsep}{3.5pt}\begin{tabular}{lrrrrrrr}
\toprule
Method & LV & RV & LA & RA & Myo & Root & Mean \\
\midrule
\multicolumn{8}{l}{\emph{Dice}} \\
Unregistered & 0.633 & 0.659 & 0.729 & 0.648 & 0.475 & 0.553 & 0.616 \\
\cmidrule(l){1-8}
IDIR & 0.893 & 0.789 & 0.926 & 0.763 & 0.850 & 0.930 & 0.858 \\
IDIR$^\dagger$ & 0.815 & 0.762 & 0.824 & 0.718 & 0.863 & 0.883 & 0.811 \\
ccIDIR & 0.801 & 0.761 & 0.816 & 0.721 & 0.856 & 0.858 & 0.802 \\
Temporal-IDIR & 0.900 & 0.824 & 0.931 & 0.805 & \textbf{0.887} & 0.940 & 0.881 \\
Temporal-IDIR$^\dagger$ & 0.898 & 0.825 & 0.929 & 0.806 & 0.886 & \textbf{0.941} & 0.881 \\
ftIDIR (Ours) & \textbf{0.922} & \textbf{0.863} & \textbf{0.946} & \textbf{0.855} & \textbf{0.887} & 0.940 & \textbf{0.902} \\
\midrule
\multicolumn{8}{l}{\emph{HD95 (mm)}} \\
Unregistered & 11.98 & 13.68 & 8.88 & 16.29 & 9.69 & 7.37 & 11.31 \\
\cmidrule(l){1-8}
IDIR & 4.48 & 12.05 & 3.64 & 12.53 & 3.93 & 1.90 & 6.42 \\
IDIR$^\dagger$ & 13.03 & 15.93 & 10.21 & 15.01 & 5.25 & 3.59 & 10.50 \\
ccIDIR & 13.70 & 15.84 & 10.22 & 14.95 & 5.30 & 4.14 & 10.69 \\
Temporal-IDIR & 4.40 & 11.65 & 3.85 & 10.41 & 2.88 & 1.63 & 5.80 \\
Temporal-IDIR$^\dagger$ & 4.48 & 11.32 & 3.97 & 10.22 & 2.96 & \textbf{1.51} & 5.74 \\
ftIDIR (Ours) & \textbf{2.86} & \textbf{6.31} & \textbf{2.35} & \textbf{7.17} & \textbf{2.72} & 1.52 & \textbf{3.82} \\
\bottomrule
\end{tabular}
}
\end{table}

\clearpage
\section{Drift around the cardiac cycle}\label{app:drift}

\begin{figure}[htbp]
\floatconts
  {fig:cycle_drift}%
  {\caption{Drift around the cardiac cycle on the CCTA subjects: points
  within the heart mask tracked from ED (left) or ES (right) through each
  consecutive registration, as their mean distance from the direct
  registration from the start phase to the phase reached, from the second
  registration on (the first is the direct registration). Median over
  subjects with the interquartile range, as ccIDIR's Taylor inference
  diverges in a few pairs, on a log axis.}}%
  {\includegraphics[width=\linewidth]{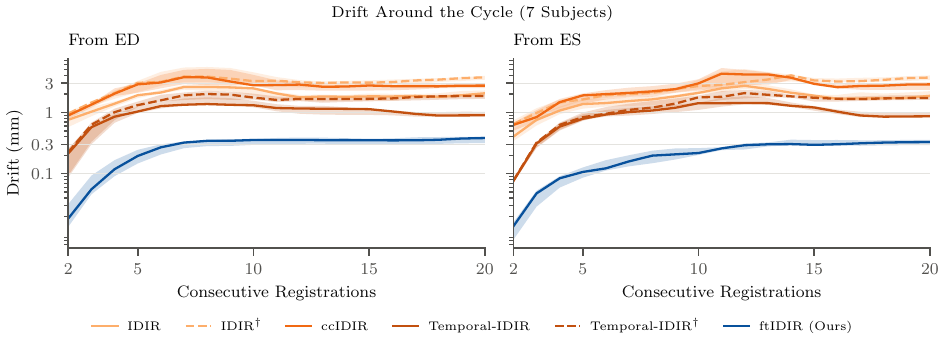}}
\end{figure}

\clearpage
\section{Folding and smoothness}\label{app:smoothness}

\begin{table}[htbp]
\floatconts
  {tab:smoothness}%
  {\caption{Folding and smoothness on every dataset: the percentage of folded
  voxels ($\det J\le0$) and the standard deviation of $\log\det J$ (clamped at
  $10^{-9}$, as in Learn2Reg) within the mask, averaged over both directions
  of each registration from EI (or ED) to every other phase, or of
  each pair of consecutive phases around the cycle; mean over subjects, with the worst subject in parentheses.}}%
  {\small
  \begin{tabular}{lrrrr}
\toprule
 & \multicolumn{2}{c}{From EI (ED)} & \multicolumn{2}{c}{Consecutive Phases} \\
\cmidrule(lr){2-3}\cmidrule(lr){4-5}
Method & Folded (\%) & SD $\log\det J$ & Folded (\%) & SD $\log\det J$ \\
\midrule
\multicolumn{5}{l}{\emph{DIR-Lab}} \\
IDIR & 0.016 (0.15) & 0.15 (0.38) & 0.014 (0.12) & 0.12 (0.31) \\
IDIR$^\dagger$ & 0.036 (0.23) & 0.24 (0.62) & 0.0070 (0.063) & 0.15 (0.39) \\
ccIDIR & 0.0089 (0.026) & 0.20 (0.32) & 0.0081 (0.029) & 0.16 (0.30) \\
Temporal-IDIR & 0.067 (0.31) & 0.43 (1.00) & 0.011 (0.029) & 0.19 (0.33) \\
Temporal-IDIR$^\dagger$ & 0.065 (0.29) & 0.43 (0.97) & 0.013 (0.034) & 0.19 (0.34) \\
ftIDIR (Ours) & 0.000027 (0.00022) & 0.13 (0.17) & 0.000014 (0.00014) & 0.09 (0.13) \\
\midrule
\multicolumn{5}{l}{\emph{POPI}} \\
IDIR & 0.11 (0.30) & 0.31 (0.71) & 0.032 (0.10) & 0.16 (0.46) \\
IDIR$^\dagger$ & 0.015 (0.038) & 0.23 (0.38) & 0.0072 (0.031) & 0.15 (0.32) \\
ccIDIR & 0.013 (0.049) & 0.21 (0.41) & 0.017 (0.074) & 0.19 (0.48) \\
Temporal-IDIR & 0.058 (0.18) & 0.42 (0.79) & 0.011 (0.034) & 0.17 (0.37) \\
Temporal-IDIR$^\dagger$ & 0.055 (0.14) & 0.41 (0.70) & 0.011 (0.036) & 0.17 (0.37) \\
ftIDIR (Ours) & 0.0024 (0.0096) & 0.14 (0.20) & 0.0017 (0.0096) & 0.09 (0.17) \\
\midrule
\multicolumn{5}{l}{\emph{CCTA}} \\
IDIR & 0.0011 (0.0074) & 0.19 (0.26) & 0.000017 (0.00012) & 0.06 (0.06) \\
IDIR$^\dagger$ & 0.0012 (0.0086) & 0.15 (0.25) & 0.00051 (0.0036) & 0.06 (0.12) \\
ccIDIR & 0.018 (0.12) & 0.21 (0.70) & 0.0029 (0.021) & 0.08 (0.24) \\
Temporal-IDIR & 0.12 (0.39) & 0.59 (1.29) & 0.029 (0.19) & 0.20 (0.91) \\
Temporal-IDIR$^\dagger$ & 0.15 (0.51) & 0.65 (1.47) & 0.050 (0.34) & 0.24 (1.21) \\
ftIDIR (Ours) & 0.00013 (0.00094) & 0.21 (0.29) & 0 (0) & 0.05 (0.06) \\
\bottomrule
\end{tabular}
}
\end{table}

\end{document}